\documentclass[11pt]{article}

\usepackage[preprint]{acl}

\usepackage{times}
\usepackage{latexsym}

\usepackage[T1]{fontenc}

\usepackage[utf8]{inputenc}

\usepackage{microtype}

\usepackage{xspace}
\newcommand{\dalg}{\ensuremath{\mathrm{D}^{2}\mathrm{G}}\xspace}

\usepackage{inconsolata}

\usepackage{graphicx}
\usepackage{multirow}
\usepackage{hyperref}
\usepackage{amssymb}
\usepackage{xcolor}
\usepackage{mathtools}
\usepackage{booktabs}
\usepackage{amsmath,amsfonts}
\usepackage{algorithm}
\usepackage{algpseudocode}
\usepackage{array}
\usepackage{amsthm}

\newtheorem{theorem}{Theorem}[section]
\newtheorem{proposition}[theorem]{Proposition}

\theoremstyle{definition}
\newtheorem{definition}[theorem]{Definition}
\theoremstyle{remark}
\newtheorem{remark}[theorem]{Remark}
\newtheorem{example}[theorem]{Example}

\title{More Models or More Samples? Budget-Aware Selection for Correlated LLM Ensembles}

\makeatletter
\@ifpackagewith{acl}{review}{}{\setlength{\titlebox}{19\baselineskip}}
\makeatother

\author{%
  \textbf{Ye Su\textsuperscript{1,2,\textdagger}},
  \textbf{Shixin Ye\textsuperscript{3,\textdagger}},
  \textbf{Kaishuo Ren\textsuperscript{4}},
  \textbf{Zhijun Chen\textsuperscript{5}},\\
  \textbf{Qianren Mao\textsuperscript{6}},
  \textbf{Bing Li\textsuperscript{7}},
  \textbf{Deyu Zhou\textsuperscript{8,*}},
  \textbf{Yong Liu\textsuperscript{3,*}}\\[0.4em]
  {\small \textsuperscript{1}Shenzhen Institutes of Advanced Technology,
  Chinese Academy of Sciences, Shenzhen, China}\\
  {\small \textsuperscript{2}University of Chinese Academy of Sciences,
  Beijing, China}\\
  {\small \textsuperscript{3}Gaoling School of Artificial Intelligence,
  Renmin University of China, Beijing, China}\\
  {\small \textsuperscript{4}Beihang University, Beijing, China}\\
  {\small \textsuperscript{5}Department of Computing,
  The Hong Kong Polytechnic University, Hong Kong, China}\\
  {\small \textsuperscript{6}Zhongguancun Laboratory, Beijing, China}\\
  {\small \textsuperscript{7}Nanyang Technological University, Singapore}\\
  {\small \textsuperscript{8}Southeast University, Nanjing, China}\\[0.4em]
  {\small \textsuperscript{\textdagger} Equal contribution}\\
  {\small \textsuperscript{*}\textbf{Corresponding authors}\quad
  \href{mailto:d.zhou@seu.edu.cn}{\texttt{d.zhou@seu.edu.cn}}\quad
  \href{mailto:liuyonggsai@ruc.edu.cn}{\texttt{liuyonggsai@ruc.edu.cn}}}%
}

\begin{document}
\maketitle

\begin{abstract}
Under a fixed call budget, should a large language model (LLM) ensemble query a new model or resample one already selected? When models share errors, individual accuracy alone cannot determine which call provides more information. We introduce \emph{Depth-or-Diversity Greedy} (\dalg{}), which learns a fixed allocation from labeled calibration data. At each step, it selects the call with the highest estimated information gain about the correct answer given previously
selected responses. For finite answer sets, we establish an approximation guarantee for information utility under joint exchangeability and uniformly accurate gain estimates. The bound separates residual response dependence from estimation error. Even with exact gains, \dalg{} can spend its entire budget
on one model and capture an arbitrarily small fraction of the information other models provide jointly. Our counterexamples also show that the dependence coefficient is sharp. Across eight benchmarks and two model pools, \dalg{} achieves higher mean accuracy than repeatedly sampling the model with the highest calibration accuracy when both use four calls and plurality voting. A lightweight residual aggregator further improves accuracy without extra LLM calls, primarily by resolving ties.
\end{abstract}

\section{Introduction}
\label{sec:introduction}

Large language model (LLM) ensembles can improve predictions by sampling one model repeatedly \citep{wang2022self} or combining responses from different models
\citep{jiang2023llm,lv2024urg,wang2025mixture}. With a fixed number of calls, both strategies compete for the same budget. \textbf{\emph{Should an ensemble spend its next call on a new model or request another response from a model it has already queried?}} A new model may reproduce an error shared by the others, while a second sample from the same model may correct an earlier mistake. Individual accuracy alone cannot tell us which call adds more information about the correct answer.

Prior work on adaptive sampling studies how many responses to draw from one model \citep{aggarwal2023adaptive,feng2026optimal}, while budgeted ensemble selection determines which models to query \citep{huang2025thriftllm,turkmen2026don}. BEST-Route jointly chooses a model and its sample count for each query \citep{ding2025best}. Other approaches distribute calls across multiple models. ModelSwitch assigns equal sampling budgets to models and can stop early based on response consistency \citep{chen2026modelswitch}. SPLIT plans model sampling and
verification together by estimating the probability that a verifier selects a correct answer \citep{iyengar2026split}. Equal budgets can overlook differences in what each model adds, while a plan optimized for one verifier may depend on how that verifier ranks responses. We ask a question that precedes the choice of an aggregation rule. \textbf{\emph{When models share errors, how should we divide a fixed call budget among them to obtain the most information about the correct
answer?}}

To address this question, we propose \emph{Depth-or-Diversity Greedy} (\dalg{}). On labeled calibration examples, \dalg{} estimates how much each model's next response would reduce uncertainty about the correct answer given the responses already selected. It then assigns the next call to the model with the largest estimated gain. The resulting call counts are fixed before inference and apply to every test question in the task. We can then evaluate how much the allocation improves prediction under a common voting rule and how much more a learned aggregator can gain from the same responses. Our contributions are threefold.
\begin{itemize}
    \item \textbf{A common criterion for first and repeated calls.}
    We extend information-based model selection \citep{turkmen2026don} to individual calls for tasks with a finite answer set. The same conditional information gain determines whether to increase model diversity by adding a new model or increase sampling depth by querying a selected model again. This allows different models to receive different numbers of calls within one budget.

    \item \textbf{An approximation guarantee under response dependence.}
    We show that even with exact information gains, greedy allocation can \emph{overinvest in sampling depth and overlook complementary evidence across models}. For every budget $q\geq 2$, we construct instances where \dalg{} spends all $q$ calls on one model and gains arbitrarily little information. Each of the other $q$ models is uninformative alone, yet together they determine the correct answer. Building on \citet{cheng2022greedy}, we establish an approximation guarantee for information utility under joint exchangeability and uniformly accurate gain estimates. The bound separates residual dependence from estimation error, and our counterexamples show that its dependence coefficient $q-1$ cannot be reduced uniformly.

    \item \textbf{Separating the gains from allocation and aggregation.}
    Across eight multiple-choice benchmarks, we compare \dalg{} with repeatedly sampling the strongest model and querying each model once under the same four-call budget. \dalg{} achieves the highest mean accuracy and macro-F1 in both
    model pools under all four aggregation settings. With plurality voting fixed, reallocating calls improves mean accuracy over strongest-model sampling by 0.49 and 0.20 percentage points in the small and large pools, respectively.
    On the same responses, residual aggregation adds another 0.41 and 0.36 points without further LLM calls. Most of the net gain from aggregation comes from questions with tied votes.
\end{itemize}

\section{Problem Formulation}
\label{sec:problem}

In this section, we formulate how to divide a fixed budget of LLM calls across models. With four calls, for example, an ensemble can query four models once each, query one model four times, or query one model twice and two others once each.

\subsection{Call-Level Budget Allocation}
\label{sec:call-allocation}

Let $X$ denote an input question and $Y$ its correct answer from a finite label set $\mathcal{Y}$. Let $U$ denote task information available before any call, such as the number of answer options. We treat $U$ as a constant when no such information is used.

The ensemble has access to $M$ models indexed by $\mathcal{G}=\{1,\ldots,M\}$ and a budget of $q\geq 1$ calls per input. Each call consumes one unit of this budget. A candidate call $e=(g,r)$ denotes the $r$-th draw from model $g$, where $g\in\mathcal{G}$ and $r\in[q]=\{1,\ldots,q\}$. The set of candidate calls is $\mathcal{E}=\mathcal{G}\times[q]$. Let $A_e$ denote the parsed answer to call $e$, taking values in $\mathcal{A}=\mathcal{Y}\cup\{\bot\}$, where $\bot$ denotes a refusal or an unparseable response. The prompt template, parser, and decoding settings for each model are fixed across repeated draws. For any $S\subseteq\mathcal{E}$, write $A_S=(A_e)_{e\in S}$ for the answers indexed by $S$.

\begin{definition}[LLM call allocation]
\label{def:call-allocation}
An allocation is a set $Q\subseteq\mathcal{E}$ with $|Q|\leq q$. The \emph{sampling depth} of model $g$ is its number of calls, $n_g(Q)=|\{r\in[q]:(g,r)\in Q\}|$. The \emph{model diversity} of $Q$ is the number of distinct models queried, $d(Q)=|\{g\in\mathcal{G}:n_g(Q)>0\}|$.
\end{definition}

We learn one allocation from labeled calibration data and use it for every test input in the task. The following condition lets us describe an allocation by how often each model is queried.

\begin{definition}[Joint call exchangeability]
\label{def:joint-exchangeability}
Repeated calls are \emph{jointly exchangeable} if, for any choice of a permutation $\pi_g$ of $[q]$ for each model $g$,
\[
\begin{aligned}
&\bigl(X,Y,U,(A_{(g,r)})_{(g,r)\in\mathcal{E}}\bigr)\\
&\quad\stackrel{d}{=}
\bigl(X,Y,U,(A_{(g,\pi_g(r))})_{(g,r)\in\mathcal{E}}\bigr),
\end{aligned}
\]
where $\stackrel{d}{=}$ denotes equality in distribution.
\end{definition}

The permutation changes only the draw index $r$ in $(g,r)$, keeping the model identity $g$ fixed. For example, swapping the first two draws from one model preserves their joint distribution with all other answers and $(X,Y,U)$. Different models may have different response distributions, and repeated draws may be dependent. Appendix~\ref{app:calibration} gives a sufficient condition for joint exchangeability.

Under joint exchangeability, we can relabel the calls in any fixed allocation $Q$ as the first $n_g(Q)$ draws of each model $g$ while preserving the joint distribution of the selected answers and $(X,Y,U)$. The next available call to model $g$ is then $(g,n_g(Q)+1)$ whenever $n_g(Q)<q$.

\subsection{Information-Based Allocation Objective}
\label{sec:allocation-objective}

Two models with similar accuracy may answer the same questions correctly or succeed on different questions. To account for such overlap, we evaluate how much the selected answers jointly reduce uncertainty about $Y$ beyond what is known from $U$
\citep{cheng2022greedy,turkmen2026don}.

\begin{definition}[Information utility]
\label{def:utility}
For any set of calls $S\subseteq\mathcal{E}$, its information utility is
\begin{equation}
\label{eq:call-utility}
\begin{aligned}
J(S) &= I(Y;A_S\mid U)\\
     &= H(Y\mid U)-H(Y\mid U,A_S),
\end{aligned}
\end{equation}
where $I$ denotes conditional mutual information and $H$ denotes conditional entropy. An optimal allocation under budget $q$ is
\begin{equation}
\label{eq:joint-allocation}
Q_q^*\in\arg\max_{\substack{Q\subseteq\mathcal{E}\\|Q|\leq q}} J(Q).
\end{equation}
\end{definition}

Under logarithmic loss, Eq.~\eqref{eq:call-utility} gives the reduction in the minimum expected loss when a predictor observes both $U$ and $A_S$ instead of $U$ alone \citep{cover2001elements}. Eq.~\eqref{eq:joint-allocation} allows the sampling patterns used in self-consistency \citep{wang2022self} and multi-model ensembles \citep{jiang2023llm}, as well as mixtures of the two.

The information gained from a call can increase when other answers are available. To bound this increase, we measure how strongly responses remain dependent even after the correct answer is known.

\begin{definition}[Residual call dependence]
\label{def:residual-dependence}
Let $S\subseteq T$ be two sets of calls, and let $e$ be a call outside $T$. For budget $q$, define
\[
\Gamma_{2q}=
\max_{\substack{S\subseteq T\subseteq\mathcal{E}\\
                 |T|\leq 2q-1,\ e\in\mathcal{E}\setminus T}}
I\!\left(A_e;A_{T\setminus S}\mid Y,U,A_S\right).
\]
\end{definition}

Two feasible allocations together contain at most $2q$ calls. Reserving one for $e$ leaves at most $2q-1$ in $T$. If all answers are mutually independent given $(Y,U)$, then $\Gamma_{2q}=0$. Section~\ref{sec:theory} shows that $\Gamma_{2q}$ bounds how much adding the answers in $T\setminus S$ can increase the information gain of $e$.

\section{Depth-or-Diversity Greedy}
\label{sec:method}

In this section, we introduce \emph{Depth-or-Diversity Greedy} (\dalg{}), an offline algorithm for the allocation problem in Eq.~\eqref{eq:joint-allocation}. It assigns one call at a time by comparing the information gained from querying a new model with that from sampling a selected model again. The resulting plan is
fixed before inference.

\subsection{Call-Level Calibration Data}
\label{sec:calibration-data}

For each of $N\geq q$ labeled calibration inputs, we query each of the $M$ models $q$ times using its test-time prompt template and decoding settings. Each record contains the question $x_i$, context $u_i$, correct answer $y_i$, and all $Mq$ parsed answers $a_{i,g,r}$, where $i$ indexes inputs, $g$ indexes models, and $r$ indexes draws. We fix the draw order independently of the responses.

We partition the records into $q$ nonempty, disjoint calibration stages $\mathcal{D}_0,\ldots,\mathcal{D}_{q-1}$. At step $t$, the calls selected so far depend only on earlier stages. We score all candidates on the same records in $\mathcal{D}_t$. Each record contains both the previously selected and candidate answers, so selection requires no further generation.

\subsection{Greedy Call Allocation}
\label{sec:greedy-allocation}

Let $Q_t$ be the calls selected after $t$ steps, with $Q_0=\varnothing$. Under joint exchangeability (Definition~\ref{def:joint-exchangeability}), all unused calls to the same model have equal population gain given $Q_t$. We therefore consider only the next draw $e_t(g)=(g,n_g(Q_t)+1)$ from each model $g$. At each step $t<q$, we estimate $I(Y;A_{e_t(g)}\mid U,A_{Q_t})$ for every model $g$. We denote this estimate by $\widehat{I}_t(g)$ and compute it from smoothed frequency tables on $\mathcal{D}_t$, grouping questions by the categorical context $U$ and the answers to the calls in $Q_t$. In our experiments, $U$ is the number of answer options.

We select the highest-scoring call, breaking ties by a fixed model order.
\begin{equation}
\label{eq:d2g-update}
\begin{aligned}
g_t &\in \arg\max_{g\in\mathcal{G}}\widehat{I}_t(g),\\
Q_{t+1} &= Q_t\cup\{e_t(g_t)\}.
\end{aligned}
\end{equation}
A first call to a model increases diversity, while another call to a selected model increases its sampling depth. For example, suppose the first step selects model~1. On $\mathcal{D}_1$, Eq.~\eqref{eq:d2g-update} compares a second draw from model~1 with a first draw from each other model. For each question in this new stage, the comparison uses model~1's cached first answer to that same question. After $q$ steps, we return $\widehat{Q}_q=Q_q$ and the call counts $\widehat{n}_g=n_g(\widehat{Q}_q)$ for each $g\in\mathcal G$. Appendix~\ref{app:cmi-estimator} gives the estimator and Algorithm~\ref{alg:d2g} summarizes the allocation procedure.

\subsection{Prediction with the Selected Allocation}
\label{sec:aggregation}

For each test question, we request $\widehat{n}_g$ responses from each model $g$. Let $V_y$ be the number of valid votes for legal label $y$. A residual aggregator scores each label as
\[
z_{\theta}(y)=\log(1+V_y)+\theta^\top\phi_y,
\]
where $\phi_y$ encodes model-specific support, within-model consistency, and agreement across models. The learned weights $\theta$ are shared across labels. Our four-model pools use 19 features (Appendix~\ref{app:aggregation}). With $\theta=0$, the scores give the same ranking as vote counts. The learned correction can distinguish equally supported labels by which models voted for them.

We apply softmax over all legal labels and train the aggregator by minimizing regularized negative log-likelihood. We select the regularization strength by cross-validation, relearning the allocation and fitting the aggregator on the training portion of each split. We then refit both on all calibration records and freeze them for testing. We predict the highest-scoring legal label, breaking ties by vote count and then alphabetically. If all responses are invalid, we return $\bot$.

\section{Theoretical Analysis}
\label{sec:theory}

In this section, we compare the information utility of \dalg{} with that of the best allocation under the same call budget. We show how dependence among responses affects the guarantee and why even exact information gains can lead \dalg{} to spend every call on one model when querying different models would be optimal.

\subsection{How Response Dependence Affects Call Value}

For a set of calls $S\subseteq\mathcal E$ and a candidate $e\in\mathcal E\setminus S$, the marginal gain in information utility (Eq.~\eqref{eq:call-utility}) is
\[
\begin{aligned}
\Delta(e\mid S)
&=J(S\cup\{e\})-J(S)\\
&=I(Y;A_e\mid U,A_S)\geq 0.
\end{aligned}
\]
Thus, adding a call cannot decrease information utility. The challenge for greedy selection is that two answers may reveal little individually but become informative together.

Even when calls use independent sampling given the question, their answers can remain dependent given the correct label. For example, among questions with the same correct option, several models may struggle with the same difficult questions. Following the analysis of approximate diminishing returns in \citet{cheng2022greedy}, we bound how much a call's gain can increase as other answers become available. For $S\subseteq T\subseteq\mathcal E$ with $|T|\leq 2q-1$ and $e\in\mathcal E\setminus T$, the chain rule gives
\[
\begin{aligned}
&\Delta(e\mid T)-\Delta(e\mid S)\\
&\quad= I(A_e;A_{T\setminus S}\mid Y,U,A_S)\\
&\qquad- I(A_e;A_{T\setminus S}\mid U,A_S)\\
&\quad\leq \Gamma_{2q}.
\end{aligned}
\]
The first term is bounded by the residual dependence in Definition~\ref{def:residual-dependence}, and the second is nonnegative. A small $\Gamma_{2q}$ therefore limits how much greedy selection can undervalue a call because other answers have yet to be collected.

\subsection{A Dependence-Aware Greedy Guarantee}

Joint exchangeability (Definition~\ref{def:joint-exchangeability}) ensures that, for any fixed partial allocation, all unused calls to the same model have equal population gain. Thus, comparing one candidate per model suffices to find the largest population gain among all unused calls when the gains are known exactly.

For the estimated scores in Eq.~\eqref{eq:d2g-update}, let $\xi\geq 0$ be an error tolerance. Write $\mathcal C_\xi$ for the event that
\[
\max_{\substack{0\leq t<q\\g\in\mathcal G}}
\bigl|\widehat I_t(g)-\Delta(e_t(g)\mid Q_t)\bigr|
\leq \xi .
\]
This event covers the $qM$ scores compared along the realized greedy run. Each population gain is evaluated at the allocation reached at that step. Probability is over the calibration data, including the sampled answers, and any randomness in selection and stage assignment.

\begin{theorem}[Guarantee for \dalg{}]
\label{thm:d2g}
Let $q\geq 1$ be an integer, $Q_q^*$ an optimal allocation in Eq.~\eqref{eq:joint-allocation}, and $\widehat Q_q$ the allocation returned by \dalg{}. Suppose joint exchangeability holds and $\Pr(\mathcal C_\xi)\geq 1-\delta$ for some $\delta\in(0,1)$. Then, with probability at least $1-\delta$,
\begin{equation}
\label{eq:d2g-guarantee}
\begin{aligned}
J(\widehat Q_q)
&\geq \alpha_q\bigl[J(Q_q^*)-(q-1)\Gamma_{2q}
             -2q\xi\bigr],\\
\alpha_q&=1-(1-1/q)^q .
\end{aligned}
\end{equation}
\end{theorem}

\begin{proof}
    The complete proof of Theorem~\ref{thm:d2g} is given in Appendix~\ref{app:proof-thm-d2g}.
\end{proof}

\begin{remark}
To compare the current allocation with the optimum, we add the missing optimal calls one at a time. The first is evaluated at the current allocation. At most $q-1$ subsequent calls can gain value from earlier additions. This explains the coefficient of $\Gamma_{2q}$. Estimation can overvalue the selected call and undervalue the best candidate by up to $\xi$ each. The lower bound is positive when $J(Q_q^*)>(q-1)\Gamma_{2q}+2q\xi$. With zero residual dependence and exact scores, we recover the classical greedy factor $\alpha_q$ \citep{nemhauser1978analysis}.
\end{remark}

\subsection{When Greedy Allocation Favors Repetition}

The next result shows that the dependence penalty in Eq.~\eqref{eq:d2g-guarantee} has a coefficient that cannot be reduced for all instances, even when the scores are exact.

\begin{proposition}[Sharp dependence coefficient]
\label{prop:greedy-failure}
For every integer $q\geq2$ and every $\rho>0$, there is an instance with $q+1$ models, $2^{q-1}$ legal labels, and jointly exchangeable repeated calls for which \dalg{} with exact gains satisfies
\[
J(Q_q^*)=(q-1)\Gamma_{2q}>0,\qquad
\frac{J(\widehat Q_q)}{J(Q_q^*)}<\rho .
\]
In this instance, \dalg{} queries one model $q$ times, whereas an optimal allocation queries each of the other $q$ models once. Consequently, replacing $q-1$ by any smaller coefficient in Eq.~\eqref{eq:d2g-guarantee} invalidates the bound in general.
\end{proposition}

\begin{proof}
    The complete proof of Proposition~\ref{prop:greedy-failure} is given in Appendix~\ref{app:proof-greedy-failure}.
\end{proof}

\begin{remark}
In this construction, each of the $q$ complementary models reveals nothing about the answer on its own. Together they determine it exactly. One other model offers a small positive gain on every draw, so \dalg{} keeps sampling it and never acquires the first piece of complementary evidence. This failure persists for every budget $q\geq2$, even without estimation error.
\end{remark}

\begin{example}[Two calls, three models]
\label{ex:greedy-failure}
Consider the case $q=2$ in Proposition~\ref{prop:greedy-failure}. Two switches are independently on or off with equal probability. The question is whether their states differ. Model~1 answers \emph{yes} exactly when the first switch is on, and model~2 does the same for the second switch. Model~3 answers correctly with probability $0.6$ on every input, with independent errors across calls. 

Neither switch alone reveals whether the states differ, so \dalg{} selects model~3 first. Even given its answer, each switch alone remains uninformative. A second call to model~3 still provides positive information gain, so \dalg{} selects it again.

Let $h(p)=-p\log p-(1-p)\log(1-p)$ denote binary entropy. The two responses from model~3 agree with probability $0.6^2+0.4^2=0.52$. By the chain rule, their total
information utility is
\[
\begin{aligned}
J(\widehat Q_2)
&=\log 2-h(0.4)+h(0.52)-h(0.4)\\
&\approx 0.0395\text{ nats}.
\end{aligned}
\]
Querying models~1 and~2 once each determines the correct answer exactly by checking whether their responses differ, giving $J(Q_2^*)=\log 2\approx 0.6931$ nats. Consequently, even with exact gains, \dalg{} obtains only $5.69\%$ of the optimal information utility.
\end{example}

\section{Experiments}
\label{sec:setup}

In this section, we describe the datasets, model pools, and evaluation protocol.

\begin{table*}[t]
\centering
\small
\setlength{\tabcolsep}{3pt}
\renewcommand{\arraystretch}{1.05}
\definecolor{DTwoBestRed}{RGB}{139,0,0}
\definecolor{DTwoSecondBlue}{RGB}{0,82,204}
\newcommand{\bestscore}[1]{\textcolor{DTwoBestRed}{\textbf{#1}}}
\newcommand{\secondscore}[1]{\textcolor{DTwoSecondBlue}{\textbf{#1}}}
\begin{tabular*}{\textwidth}{@{\extracolsep{\fill}}lcccccc@{}}
\toprule
& \multicolumn{3}{c}{Small-model pool}
& \multicolumn{3}{c}{Large-model pool} \\
\cmidrule(lr){2-4}\cmidrule(lr){5-7}
Dataset
& Strongest & Uniform & \dalg{}
& Strongest & Uniform & \dalg{} \\
\midrule
ARC-Easy
& 95.58 / 96.48
& \secondscore{95.66} / \secondscore{96.52}
& \bestscore{95.92} / \bestscore{96.73}
& 98.61 / 98.90
& \secondscore{98.86} / \secondscore{99.09}
& \bestscore{98.95} / \bestscore{99.15} \\
\quad$\Delta$
& \textbf{+0.34} / \textbf{+0.25} & \textbf{+0.26} / \textbf{+0.21} & --
& \textbf{+0.34} / \textbf{+0.25} & \textbf{+0.09} / \textbf{+0.06} & -- \\
\addlinespace[1pt]
ARC-Challenge
& \bestscore{90.19} / \bestscore{90.17}
& 88.65 / 88.62
& \secondscore{89.93} / \secondscore{89.94}
& 94.88 / 94.92
& \bestscore{96.42} / \bestscore{96.45}
& \secondscore{96.25} / \secondscore{96.28} \\
\quad$\Delta$
& \textit{-0.26} / \textit{-0.23} & \textbf{+1.28} / \textbf{+1.32} & --
& \textbf{+1.37} / \textbf{+1.36} & \textit{-0.17} / \textit{-0.17} & -- \\
\addlinespace[1pt]
OpenBookQA
& \bestscore{88.20} / \bestscore{87.95}
& \secondscore{88.00} / \secondscore{87.94}
& \bestscore{88.20} / \bestscore{87.95}
& \bestscore{96.40} / \bestscore{96.39}
& \secondscore{96.00} / \secondscore{95.92}
& \secondscore{96.00} / 95.91 \\
\quad$\Delta$
& 0.00 / 0.00 & \textbf{+0.20} / \textbf{+0.01} & --
& \textit{-0.40} / \textit{-0.48} & 0.00 / \textit{-0.01} & -- \\
\addlinespace[1pt]
RACE
& 79.39 / 79.29
& \bestscore{81.50} / \bestscore{81.35}
& \secondscore{80.64} / \secondscore{80.50}
& \secondscore{90.76} / \secondscore{90.71}
& \bestscore{90.88} / \bestscore{90.81}
& 90.64 / 90.56 \\
\quad$\Delta$
& \textbf{+1.25} / \textbf{+1.21} & \textit{-0.86} / \textit{-0.85} & --
& \textit{-0.12} / \textit{-0.15} & \textit{-0.24} / \textit{-0.25} & -- \\
\addlinespace[1pt]
LogiQA
& \secondscore{52.23} / \secondscore{52.15}
& 50.84 / 50.42
& \bestscore{54.22} / \bestscore{53.80}
& \bestscore{69.74} / \bestscore{69.68}
& 66.82 / 66.41
& \secondscore{68.36} / \secondscore{68.22} \\
\quad$\Delta$
& \textbf{+1.99} / \textbf{+1.65} & \textbf{+3.38} / \textbf{+3.38} & --
& \textit{-1.38} / \textit{-1.46} & \textbf{+1.54} / \textbf{+1.81} & -- \\
\addlinespace[1pt]
AQuA-RAT
& 77.56 / 76.31
& \secondscore{80.31} / \secondscore{79.03}
& \bestscore{81.10} / \bestscore{80.08}
& 87.80 / 87.03
& \secondscore{88.19} / \secondscore{87.34}
& \bestscore{88.58} / \bestscore{87.81} \\
\quad$\Delta$
& \textbf{+3.54} / \textbf{+3.77} & \textbf{+0.79} / \textbf{+1.05} & --
& \textbf{+0.78} / \textbf{+0.78} & \textbf{+0.39} / \textbf{+0.47} & -- \\
\addlinespace[1pt]
MedQA-USMLE
& \bestscore{61.67} / \bestscore{61.20}
& \secondscore{60.96} / \secondscore{60.70}
& \bestscore{61.67} / \bestscore{61.20}
& 80.83 / 80.51
& \secondscore{80.91} / \secondscore{80.77}
& \bestscore{81.85} / \bestscore{81.68} \\
\quad$\Delta$
& 0.00 / 0.00 & \textbf{+0.71} / \textbf{+0.50} & --
& \textbf{+1.02} / \textbf{+1.17} & \textbf{+0.94} / \textbf{+0.91} & -- \\
\addlinespace[1pt]
MMLU
& \secondscore{74.09} / \secondscore{74.15}
& 72.85 / 72.75
& \bestscore{74.39} / \bestscore{74.33}
& 83.09 / 83.04
& \secondscore{85.26} / \secondscore{85.20}
& \bestscore{85.96} / \bestscore{85.88} \\
\quad$\Delta$
& \textbf{+0.30} / \textbf{+0.18} & \textbf{+1.54} / \textbf{+1.58} & --
& \textbf{+2.87} / \textbf{+2.84} & \textbf{+0.70} / \textbf{+0.68} & -- \\
\midrule
Mean
& \secondscore{77.36} / \secondscore{77.21}
& 77.35 / 77.16
& \bestscore{78.26} / \bestscore{78.07}
& 87.76 / 87.65
& \secondscore{87.92} / \secondscore{87.75}
& \bestscore{88.32} / \bestscore{88.19} \\
$\Delta$ (pp)
& \textbf{+0.90} / \textbf{+0.85} & \textbf{+0.91} / \textbf{+0.90} & --
& \textbf{+0.56} / \textbf{+0.54} & \textbf{+0.41} / \textbf{+0.44} & -- \\
\bottomrule
\end{tabular*}
\caption{Accuracy / macro-F1 (\%) with a separate residual aggregator
trained for each four-call allocation. Dark red and blue mark the
best and second-best distinct values within each pool and metric,
including ties. Each $\Delta$ is the score of \dalg{} minus the
corresponding baseline in percentage points. Positive differences
are bold and negative differences are italic. Per-dataset differences
use the displayed scores. Mean differences use unrounded scores.}
\label{tab:main-results}
\end{table*}

\paragraph{Datasets and models.}
We use eight multiple-choice benchmarks to study how the balance between sampling depth and model diversity varies across tasks with a common answer format. Each question gives all models the same finite set of options. This lets us estimate information gains from predicted and gold labels during calibration and score test predictions directly against the answer key. The benchmarks include 25,202 test questions. ARC-Easy, ARC-Challenge \citep{clark2018think}, and OpenBookQA \citep{mihaylov2018suit} cover science. RACE \citep{lai2017race}, LogiQA \citep{liu2020logiqa}, and AQuA-RAT \citep{ling2017program} test reading comprehension, logical reasoning, and algebraic reasoning, respectively. MedQA-USMLE \citep{jin2021disease} tests medical knowledge, and MMLU \citep{hendrycks2021measuring} spans 57 subjects. After deduplication and removal of test overlaps, we retain 1,500 calibration questions per dataset except ARC-Challenge (1,118). We use the training splits for calibration, except for MMLU, where we use the validation split. Both pools use the same questions. The small pool contains Qwen3-1.7B, Llama-3.2-3B-Instruct, Gemma-3-4B-it, and Phi-4-mini-Instruct. The large pool contains Qwen3-14B, Ministral-3-14B-Instruct, Gemma-3-12B-it, and Phi-4.

\paragraph{Generation and calibration.}
We cache four responses per model and question using zero-shot prompts, native chat templates, temperature 0.6, top-$p$ 0.95, top-$k$ 20, and at most 4,096 generated tokens per call. Qwen thinking is disabled. Each strategy uses four of the 16 cached responses per test question and pool. For each dataset and pool, \dalg{} learns a fixed allocation in four disjoint calibration stages. We tune the regularization strength for the \dalg{} aggregator by five-fold grouped cross-validation, relearning the allocation within each training fold. We refit both components on all calibration questions and freeze them before testing.

\begin{figure*}[t]
\centering
\graphicspath{{./}{figures/}}
\includegraphics[width=\textwidth]{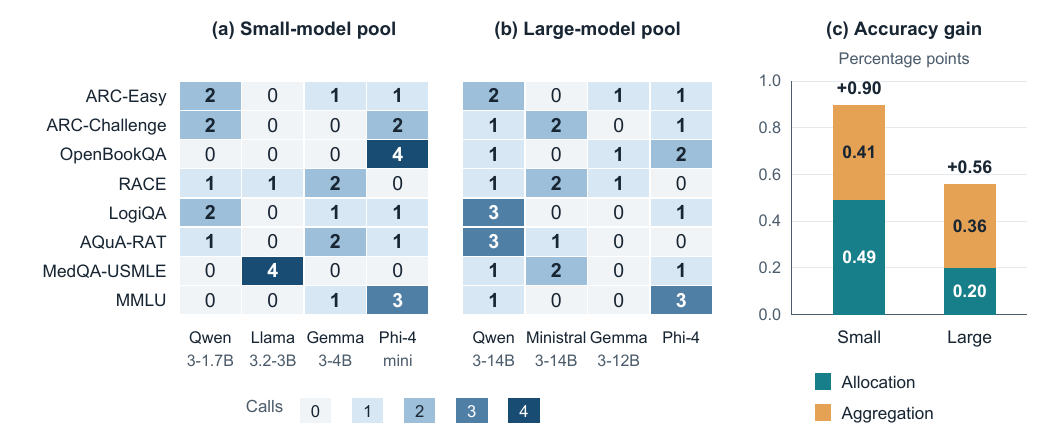}
\caption{Call allocations and mean accuracy gains. Panels (a) and (b) show the number of calls assigned to each model in the small and large pools, respectively.
Panel (c) decomposes mean accuracy gains in percentage points. The allocation gain compares \dalg{} with Strongest under plurality voting. The aggregation gain measures the improvement from replacing plurality voting with the separately trained residual aggregator on identical \dalg{} responses. All gains are averaged equally across the eight datasets.}
\label{fig:allocation-gains}
\end{figure*}

\begin{table*}[t]
\centering
\small
\setlength{\tabcolsep}{3pt}
\renewcommand{\arraystretch}{1.05}
\definecolor{DTwoBestRed}{RGB}{139,0,0}
\definecolor{DTwoSecondBlue}{RGB}{0,82,204}
\newcommand{\bestscore}[1]{\textcolor{DTwoBestRed}{\textbf{#1}}}
\newcommand{\secondscore}[1]{\textcolor{DTwoSecondBlue}{\textbf{#1}}}
\begin{tabular*}{\textwidth}{@{\extracolsep{\fill}}ccccccc@{}}
\toprule
& \multicolumn{3}{c}{Small-model pool}
& \multicolumn{3}{c}{Large-model pool} \\
\cmidrule(lr){2-4}\cmidrule(lr){5-7}
Aggregation
& Strongest & Uniform & \dalg{}
& Strongest & Uniform & \dalg{} \\
\midrule
Plurality
& \secondscore{77.36} / \secondscore{77.21}
& 76.52 / 76.38
& \bestscore{77.85} / \bestscore{77.76}
& 87.76 / \secondscore{87.65}
& \secondscore{87.79} / \secondscore{87.65}
& \bestscore{87.96} / \bestscore{87.84} \\
\quad$\Delta$
& \textbf{+0.49} / \textbf{+0.55} & \textbf{+1.33} / \textbf{+1.38} & --
& \textbf{+0.20} / \textbf{+0.19} & \textbf{+0.17} / \textbf{+0.19} & -- \\
\addlinespace[1pt]
Separate
& \secondscore{77.36} / \secondscore{77.21}
& 77.35 / 77.16
& \bestscore{78.26} / \bestscore{78.07}
& 87.76 / 87.65
& \secondscore{87.92} / \secondscore{87.75}
& \bestscore{88.32} / \bestscore{88.19} \\
\quad$\Delta$
& \textbf{+0.90} / \textbf{+0.86} & \textbf{+0.91} / \textbf{+0.91} & --
& \textbf{+0.56} / \textbf{+0.54} & \textbf{+0.40} / \textbf{+0.44} & -- \\
\midrule
Joint
& \secondscore{77.36} / \secondscore{77.21}
& 77.24 / 77.05
& \bestscore{78.31} / \bestscore{78.12}
& 87.76 / \secondscore{87.65}
& \secondscore{87.79} / 87.64
& \bestscore{88.33} / \bestscore{88.20} \\
\quad$\Delta$
& \textbf{+0.95} / \textbf{+0.91} & \textbf{+1.07} / \textbf{+1.07} & --
& \textbf{+0.57} / \textbf{+0.55} & \textbf{+0.54} / \textbf{+0.56} & -- \\
\addlinespace[1pt]
\dalg{} reuse
& \secondscore{77.36} / \secondscore{77.21}
& 77.34 / 77.13
& \bestscore{78.26} / \bestscore{78.07}
& 87.76 / 87.65
& \secondscore{87.94} / \secondscore{87.76}
& \bestscore{88.32} / \bestscore{88.19} \\
\quad$\Delta$
& \textbf{+0.90} / \textbf{+0.86} & \textbf{+0.92} / \textbf{+0.94} & --
& \textbf{+0.56} / \textbf{+0.54} & \textbf{+0.38} / \textbf{+0.43} & -- \\
\bottomrule
\end{tabular*}
\caption{Mean accuracy / macro-F1 (\%) across eight equally weighted
datasets. Separate fits one aggregator per allocation. Joint fits
one shared aggregator with equal weight on all three allocations.
\dalg{} reuse applies the saved \dalg{} weights from Separate to
all three allocations without retraining. Colors rank allocations
within each row, pool, and metric as in Table~\ref{tab:main-results}.
Each $\Delta$ gives the gain of \dalg{} over the corresponding
baseline in percentage points, computed from the displayed scores.}
\label{tab:allocation-aggregation}
\end{table*}

\paragraph{Comparisons and evaluation.}
\textbf{Strongest} samples the model with the highest first-response calibration accuracy four times. \textbf{Uniform} queries each model once. \textbf{\dalg{}} learns per-model call counts. The main comparison (\emph{Separate}) fits a 19-parameter residual aggregator for each strategy. For each allocation, we reuse its four responses to evaluate plurality voting with alphabetical tie-breaking (\emph{Plurality}), a shared aggregator trained with equal weight on all three strategies (\emph{Joint}), and the saved \dalg{} aggregator applied to all strategies without retraining (\emph{\dalg{} reuse}). We average accuracy and macro-F1 equally across datasets. Macro-F1 covers labels present in each dataset's gold answers. Invalid predictions count as errors.

\paragraph{Environmental Setting.} We ran all models in BF16 on a Linux server (kernel 6.8.0-138-generic) equipped with four A100-SXM4 GPUs (80~GB each). The server ran Python 3.12.13, vLLM 0.14.0, PyTorch 2.9.1 (CUDA 12.8), Transformers 4.57.3, and mistral-common 1.8.8. We fitted the independent aggregators on CPUs using SciPy's L-BFGS-B optimizer and scikit-learn 1.6.1 for grouped cross-validation. Code is available in an anonymous repository at \url{https://anonymous.4open.science/r/mcqa-0WV4HZCX/README.md}.

\section{Results and Analysis}
\label{sec:results}

In this section, we examine how \dalg{} divides four calls between model diversity and repeated sampling. We compare three allocation strategies under different aggregation rules, then hold the responses fixed to measure the effect of residual aggregation. Finally, we examine which predictions change and how often a correct answer is available but missed. Appendix~\ref{app:additional-experiments} examines calibration
requirements, allocation stability, and transfer across subjects
and datasets.

\subsection{Overall Performance}
\label{sec:overall-results}

Table~\ref{tab:main-results} compares the three allocation strategies under the same four-call budget, with a separate residual aggregator trained for each strategy. Relative to Strongest, \dalg{} improves mean accuracy by 0.90 and 0.56 percentage points and mean macro-F1 by 0.85 and 0.54 points in the small and large pools, respectively. Relative to Uniform, the corresponding accuracy gains are 0.91 and 0.41 points. \dalg{} achieves higher accuracy than Strongest on five of eight datasets in each pool. It surpasses Uniform on seven datasets in the small pool and five in the large pool.

\subsection{Allocation Patterns and Gain Decomposition}
\label{sec:stage-contributions}

Table~\ref{tab:allocation-aggregation} shows that \dalg{} achieves the highest mean accuracy and macro-F1 in both pools under all four aggregation settings. Its advantage persists under identical plurality voting and shared aggregator weights, indicating that the gains extend beyond fitting an aggregator specifically to the learned allocation.

Figure~\ref{fig:allocation-gains} shows that \dalg{} assigns all four calls to a single model on OpenBookQA and MedQA-USMLE in the small pool. In the other 14 combinations of dataset and model pool, it queries two or three models and samples at least one more than once. With plurality voting held fixed, switching from Strongest to \dalg{} improves mean accuracy by 0.49 percentage points in the small pool and 0.20 in the large pool. This change improves accuracy on three datasets in the small pool and four in the large pool. The effect varies even among allocations with the same sampling depths. In the large pool, three calls to Phi-4 and one to Qwen3-14B raise voting accuracy on MMLU from 83.09\% to 85.85\%, whereas the reverse split on LogiQA lowers it from 69.74\% to 67.59\%. On the same selected responses, the separately trained residual aggregator adds 0.41 and 0.36 points on average in the small and large pools, respectively. In this comparison, the larger average gain comes from allocation in the small pool and aggregation in the large pool.

\subsection{Aggregation Behavior and Remaining Errors}
\label{sec:prediction-analysis}

\begin{table}[t]
\centering
\small
\setlength{\tabcolsep}{3pt}
\begin{tabular*}{\columnwidth}{@{\extracolsep{\fill}}lrr@{}}
\toprule
Metric & Small & Large \\
\midrule
Wrong to correct & 450 & 232 \\
Correct to wrong & 333 & 168 \\
Wrong to wrong & 204 & 68 \\
Net gain in correct answers & +117 & +64 \\
\midrule
All revisions & 987 & 468 \\
Revisions on tied votes & 962 & 466 \\
Revisions on untied votes & 25 & 2 \\
\midrule
\multicolumn{3}{@{}l}{\emph{Lower bounds for tied votes}} \\
Net gain in correct answers & \textbf{92} & \textbf{62} \\
Share of total net gain & \textbf{78.63\%} & \textbf{96.88\%} \\
\bottomrule
\end{tabular*}
\caption{Residual aggregation versus plurality voting on identical responses, pooling all 25,202 test questions per model pool. A tie occurs when multiple labels receive the most votes. The last two rows give lower bounds on the net gain from tied questions and its share of the total net gain.}
\label{tab:correction-audit}
\end{table}

Table~\ref{tab:correction-audit} shows that most of the net gain from residual aggregation comes from questions with tied votes. Across all test questions, the aggregator yields $450-333=117$ additional correct predictions in the small pool and $232-168=64$ in the large pool. It changes only 25 and 2 predictions, respectively, when one label wins the vote outright. Even if every such change corrected an error, tied questions would still contribute at least $117-25=92$ and $64-2=62$ net correct predictions. Dividing these bounds by the corresponding net gains gives lower bounds of approximately 78.63\% and 96.88\%, respectively. These results show that in both model pools, residual aggregation achieves higher accuracy than alphabetical tie-breaking on questions with tied votes.

\begin{table}[t]
\centering
\small
\setlength{\tabcolsep}{5pt}
\begin{tabular}{lrrr}
\toprule
& \multicolumn{2}{c}{Candidate coverage (\%)} & \\
\cmidrule(lr){2-3}
Pool & Strongest & Learned & \shortstack{Covered\\but wrong} \\
\midrule
Small & 86.33 & 88.97 & 2,878 \\
Large & 91.52 & 93.46 & 1,341 \\
\bottomrule
\end{tabular}
\caption{Candidate coverage across all 25,202 questions per pool. A question is covered if at least one of the four responses is correct. The last column counts questions covered by \dalg{} but answered incorrectly after residual aggregation.}
\label{tab:coverage-audit}
\end{table}

Table~\ref{tab:coverage-audit} examines whether the four responses include a correct answer. Compared with repeating the strongest model, \dalg{} raises coverage from 86.33\% to 88.97\% in the small pool and from 91.52\% to 93.46\% in the large pool. Yet on 2,878 and 1,341 questions, respectively, at least one selected response is correct and the final prediction is wrong. These cases show why obtaining a correct answer and recognizing it among conflicting responses merit separate evaluation.

\section{Conclusion and Discussion}
\label{sec:conclusion}

In this work, we presented \dalg{}, which extends information-based model selection to the joint allocation of a fixed call budget across models and repeated samples. By evaluating each call through the additional information it provides, \dalg{} places model diversity and sampling depth under a common criterion. Our theoretical analysis identifies residual response dependence and estimation error as two factors affecting the approximation guarantee for information utility. Even with exact information gains, greedy selection can spend the entire budget on one model and overlook models whose responses are individually uninformative but jointly determine the correct answer. This reveals a fundamental challenge in allocating calls among correlated LLMs that more accurate calibration alone cannot resolve.

Across eight multiple-choice benchmarks, \dalg{} combined model diversity with repeated sampling in 14 of 16 dataset--pool combinations. With four calls per question and a separately trained aggregator for each strategy, \dalg{} improved mean accuracy over Strongest by 0.90 and 0.56 percentage points in the small and large pools, respectively. Reallocating calls increased the coverage of correct answers in both pools. Selecting the correct answer among conflicting responses remained a challenge. In a 2--2 tie, for example, one option may receive both votes from a single model and the other from two distinct models. The residual aggregator can distinguish these patterns even when vote counts are identical. Across all test questions in each pool, tied votes accounted for most of the net gain from residual aggregation. These findings suggest that the value of model diversity depends both on obtaining complementary evidence and on how the ensemble uses it to resolve disagreements.

\section*{Limitations}

We evaluated \dalg{} on eight multiple-choice benchmarks. Our current method relies on a finite set of answer labels to estimate the information gain of each call and aggregate responses. This limits its direct application to open-ended question answering, where the set of valid answers varies across questions and models may express the same answer in different words. Treating each wording as a distinct answer can obscure agreement among models and make response patterns too sparse for reliable estimation. Future work could group semantically equivalent responses to each question and study how patterns of agreement within and across models can guide both call allocation and answer selection.


\bibliography{custom}

\appendix

\section{Additional Details for \dalg{}}
\label{app:estimation}

In this section, we detail how \dalg{} scores candidate calls using cached responses, how the residual aggregator represents each answer label, and how we fit both components before evaluation.

\subsection{Repeated Calls and Calibration Splits}
\label{app:calibration}

\paragraph{A sufficient sampling condition.}
Each request uses the original question and the model's fixed prompt, without access to other responses. To see when this protocol yields joint exchangeability, suppose that the decoding streams are mutually independent and independent of $(X,Y,U)$. For a fixed input $x$ and context $u$, let $p_g(a\mid x,u)$ be the probability that model $g$ returns parsed answer $a$.
This distribution is the same for every draw from $g$. The correct label is used for calibration and is never supplied to the models.

Write $A$ for the full array of parsed answers and $A^\pi$ for the array after the within-model permutations in Definition~\ref{def:joint-exchangeability}. Fix a realization $(x,y,u)$ and let $\Pr_{x,y,u}$ denote probability conditional on $(X,Y,U)=(x,y,u)$. For any array $a=(a_{g,r})$ of parsed answers, the event $A^\pi=a$ assigns draw $r$ of model $g$ the value $a_{g,\pi_g^{-1}(r)}$, where $\pi_g^{-1}$ is the inverse permutation. Thus,
\[
\begin{aligned}
\Pr_{x,y,u}(A^\pi=a)
&=\prod_{g=1}^M\prod_{r=1}^q
  p_g(a_{g,\pi_g^{-1}(r)}\mid x,u)\\
&=\prod_{g=1}^M\prod_{r=1}^q p_g(a_{g,r}\mid x,u)\\
&=\Pr_{x,y,u}(A=a).
\end{aligned}
\]
The second equality reorders factors within each model. Averaging these conditional laws over any set of inputs, labels, and contexts gives the required joint symmetry. If later prompts incorporate  earlier responses, the distribution of the next draw can depend on its position and this argument no longer applies.

\paragraph{Draw indices and calibration stages.}
In the experiments, we assign a seed to each question, model, and draw before observing the answers. The assumption concerns the sampling distribution across possible runs. Under joint exchangeability (Definition~\ref{def:joint-exchangeability}), we can represent any allocation by the first $n_g$ draws of each model $g$, where $n_g$ is the number of calls assigned to that model. This equivalence holds for population utility. In the finite cache, different draws can yield different answers, so we keep the same indices throughout selection and evaluation.

Let $\mathcal{D}$ be the calibration set of $N\geq q$ labeled records. Each record contains one question, its context and label, and all $Mq$ cached answers. We assign each record to one of $q$ nonempty, disjoint stages $\mathcal{D}_0,\ldots,\mathcal{D}_{q-1}$ before selection. At step $t$, we read the columns indexed by $Q_t$ and $e_t(g)$ from the same records in $\mathcal{D}_t$. The indices in $Q_t$ were chosen using only earlier stages.

All labels share the same calibration stages. The estimator uses the legal label set even if some labels are absent from a stage. Calibration stages determine which records score each candidate. Cross-validation folds determine which records are held out for tuning the aggregator. In each training split, we retain the original stage assignments of the training records and rerun selection on these restricted stages. Each stage must retain at least one training record.

\subsection{Estimating the Value of a Candidate Call}
\label{app:cmi-estimator}

At step $t$, fix the current allocation $Q_t$. Let $C_t=(U,A_{Q_t})$ denote the context for scoring a candidate, and let $B_{t,g}=A_{e_t(g)}$ denote model $g$'s next answer. The target score is $I(Y;B_{t,g}\mid C_t)$.

For a context $c=(u,a_{Q_t})$, let $\mathcal{Y}(u)$ be the legal label set under $u$ and let $\mathcal{A}(u)=\mathcal{Y}(u)\cup\{\bot\}$ be the corresponding
parsed-answer set. In our experiments, $u$ is the number of answer options, so the count table has $u$ rows and $u+1$ columns.

For record $i$ in stage $\mathcal{D}_t$, write $c_i=(u_i,a_{i,Q_t})$ and $b_{i,g}=a_{i,e_t(g)}$, where $a_{i,Q_t}$ lists the selected answers in selection order. Let $N_{t,g}(y,a,c)$ count the records in this stage with $(y_i,b_{i,g},c_i)=(y,a,c)$. The number of records with context $c$ is
\[
N_t(c)=\sum_{y\in\mathcal{Y}(u)}\sum_{a\in\mathcal{A}(u)}
N_{t,g}(y,a,c).
\]
This count is the same for every candidate because all candidates are scored on the same records and selected answers.

For every context observed in $\mathcal{D}_t$, we form an additively smoothed conditional distribution
\[
\widetilde{p}_{t,g}(y,a\mid c)
=
\frac{N_{t,g}(y,a,c)+\lambda}
     {N_t(c)+\lambda|\mathcal{Y}(u)||\mathcal{A}(u)|},
\]
where $\lambda>0$ is a fixed smoothing constant. Its marginal distributions are
obtained by summing over the other variable,
\[
\begin{aligned}
\widetilde{p}_{t,g}(y\mid c)
&=\sum_{a\in\mathcal{A}(u)}\widetilde{p}_{t,g}(y,a\mid c),\\[2pt]
\widetilde{p}_{t,g}(a\mid c)
&=\sum_{y\in\mathcal{Y}(u)}\widetilde{p}_{t,g}(y,a\mid c).
\end{aligned}
\]
The empirical frequency of context $c$ is $\widehat{p}_t(c)=N_t(c)/|\mathcal{D}_t|$. We first compute the mutual information within each observed context $c$,
\[
\begin{aligned}
L_{t,g}(c)
&=\sum_{y\in\mathcal{Y}(u)}\sum_{a\in\mathcal{A}(u)}
\widetilde{p}_{t,g}(y,a\mid c)\\
&\quad{}\times\log
\frac{\widetilde{p}_{t,g}(y,a\mid c)}
{\widetilde{p}_{t,g}(y\mid c)\,\widetilde{p}_{t,g}(a\mid c)}.
\end{aligned}
\]
The candidate score averages these values using the original context frequencies,
\[
\widehat{I}_t(g)=
\sum_{c:N_t(c)>0}\widehat{p}_t(c)L_{t,g}(c).
\]
We use natural logarithms and set $\lambda=0.5$ throughout. A context observed only once contributes equally to all candidates. Its smoothed tables differ at most by a permutation of answer columns, which leaves mutual information unchanged.

Algorithm~\ref{alg:d2g} makes $qM$ score evaluations per allocation run. We use $\operatorname{Score}_{\lambda}(\mathcal{D}_t,Q_t,e)$ to denote the estimator above for candidate call $e$. The first maximizer in a fixed model order wins any tie.

\begin{algorithm}[t]
\caption{Offline call allocation with \dalg{}}
\label{alg:d2g}
\begin{algorithmic}[1]
\Require Ordered model set $\mathcal{G}$, budget $q$, smoothing
         constant $\lambda$, stages $(\mathcal{D}_t)_{t=0}^{q-1}$
\State $Q_0\gets\varnothing$
\For{$t=0,\ldots,q-1$}
    \For{each $g\in\mathcal{G}$}
        \State $e_t(g)\gets(g,n_g(Q_t)+1)$
        \State $\widehat{I}_t(g)\gets
        \operatorname{Score}_{\lambda}(\mathcal{D}_t,Q_t,e_t(g))$
    \EndFor
    \State $g_t\gets$ first maximizer of $\widehat{I}_t(g)$
    \State $Q_{t+1}\gets Q_t\cup\{e_t(g_t)\}$
\EndFor
\State \Return $Q_q$ and $(n_g(Q_q))_{g\in\mathcal{G}}$
\end{algorithmic}
\end{algorithm}

\subsection{Aggregator Training and Test-Time Inference}
\label{app:aggregation}

The learned allocation $\widehat Q_q$ specifies $\widehat n_g=n_g(\widehat Q_q)$ calls to each model $g$, with $\sum_{g\in\mathcal G}\widehat n_g=q$. We use only these calls to construct aggregation features. The following specification describes the two four-model pools with $q=4$.

\paragraph{Features.}
For a question with context $u$ and legal label $y\in\mathcal Y(u)$, let $c_g(y)$ count selected answers from model $g$ supporting $y$. Define the total vote count $V_y$, support proportion $p_g(y)$, support indicator $b_g(y)$, and within-model consistency $h_g$ by
\[
\begin{aligned}
V_y &= \sum_{g=1}^4 c_g(y), &
p_g(y) &= \frac{c_g(y)}{\max(1,\widehat n_g)},\\
b_g(y)&=\mathbf{1}\{c_g(y)>0\}, &
h_g&=\sum_{a\in\mathcal Y(u)}p_g(a)^2 .
\end{aligned}
\]
Invalid responses count toward $\widehat n_g$ but cast no vote. An unqueried model contributes zeros. For each label, we concatenate the following five groups in model order, with pairs listed lexicographically.
\[
\begin{aligned}
\phi_y=\Bigl(&\bigl(c_g(y)/4\bigr)_{g=1}^4,\ 
              \bigl(p_g(y)\bigr)_{g=1}^4,\ 
              \tfrac14\sum_{g=1}^4 b_g(y),\\
             &\bigl(b_g(y)h_g\bigr)_{g=1}^4,\ 
              \bigl(b_g(y)b_{g'}(y)\bigr)_{1\leq g<g'\leq4}
              \Bigr).
\end{aligned}
\]
These groups contribute $4+4+1+4+6=19$ features. One weight vector $\theta\in\mathbb{R}^{19}$ is shared across all legal labels for each dataset and model pool. For example, two votes from one model give the same base score as one vote each from two models, but the support features differ.

\paragraph{Fitting.}
Let $a_{\widehat Q_q}$ denote the selected answers to a question. Using the score $z_\theta$ in Section~\ref{sec:aggregation}, we set
\[
p_\theta(y\mid u,a_{\widehat Q_q})
=\frac{\exp z_\theta(y)}
{\sum_{a\in\mathcal Y(u)}\exp z_\theta(a)} .
\]
All legal labels participate, including those with zero votes. For a training index set $\mathcal I$ and regularization strength $\lambda_{\mathrm{reg}}>0$, we minimize
\[
\begin{aligned}
&-\frac{1}{|\mathcal I|}\sum_{i\in\mathcal I}
\log p_\theta(y_i\mid u_i,a_{i,\widehat Q_q})\\
&\qquad+\frac{\lambda_{\mathrm{reg}}}{2}\|\theta\|_2^2 .
\end{aligned}
\]
Here $\widehat Q_q$ is learned using only the records in $\mathcal I$. We use L-BFGS-B with analytic gradients and zero initialization.

We select $\lambda_{\mathrm{reg}}$ from $\{0.01,0.1,1,10,100\}$ by five-fold cross-validation on the calibration data. Questions sharing a passage or duplicate content stay in the same fold. We stratify by option count and correct label. For each split, we rerun Algorithm~\ref{alg:d2g} on its training records, fit the aggregator for each candidate strength, and evaluate the fitted models on the held-out records. We pool held-out predictions across folds and rank strengths by accuracy, then macro-F1, both rounded to 12 decimal places. Remaining ties favor stronger regularization. We then learn the allocation and fit the aggregator on the full calibration set and freeze both.

\paragraph{Prediction.}
For each test input, we query each model $g$ exactly $\widehat n_g$ times. If all responses are invalid, we return $\bot$. Otherwise, we predict the legal label with the largest score. Scores within $10^{-12}$ of the maximum are treated as tied. We resolve ties by vote count and then alphabetically. With $\theta=0$, the strictly increasing base score and these decision rules yield the same predictions as plurality voting.

\section{Proof of Theorem~\ref{thm:d2g}}
\label{app:proof-thm-d2g}

\begin{proof}
\emph{Notation.}
Let $M\geq1$ be the number of models and $q\geq1$ the integer
call budget. Write $[q]=\{1,\ldots,q\}$,
$\mathcal G=\{1,\ldots,M\}$, and $\mathcal E=\mathcal G\times[q]$.
For a question $X$ with correct answer $Y$ and context $U$,
let $A_e$ be the parsed answer to call $e=(g,r)$, the $r$-th
draw from model $g$. For any $S\subseteq\mathcal E$, let
$A_S=(A_e)_{e\in S}$, with $A_\varnothing$ the empty tuple.
Write $H$ for entropy, $I$ for mutual information, and use
natural logarithms. By Eq.~\eqref{eq:call-utility},
\[
J(S)=I(Y;A_S\mid U).
\]
For $e\in\mathcal E\setminus S$, the marginal gain is
\[
\begin{aligned}
\Delta(e\mid S)
&=J(S\cup\{e\})-J(S)\\
&=I(Y;A_S,A_e\mid U)-I(Y;A_S\mid U)\\
&=I(Y;A_S\mid U)+I(Y;A_e\mid U,A_S)\\
&\quad-I(Y;A_S\mid U)\\
&=I(Y;A_e\mid U,A_S)\geq0 .
\end{aligned}
\]
Let $O=Q_q^*$ be an optimizer in Eq.~\eqref{eq:joint-allocation}.
Let $Q_t$ be the set selected after $t$ steps, where
$Q_0=\varnothing$ and $\widehat Q_q=Q_q$. For $g\in\mathcal G$,
define its call count and next candidate by
\[
\begin{aligned}
n_g(S)&=|\{r\in[q]:(g,r)\in S\}|,\\
e_t(g)&=(g,n_g(Q_t)+1),\quad 0\leq t<q .
\end{aligned}
\]
Let $\widehat I_t(g)$ denote the estimated gain of $e_t(g)$.
For an error tolerance $\xi\geq0$, define the event
\[
\mathcal C_\xi=
\left\{\max_{\substack{0\leq t<q\\g\in\mathcal G}}
\bigl|\widehat I_t(g)-\Delta(e_t(g)\mid Q_t)\bigr|
\leq\xi\right\}.
\]
By assumption, $\Pr(\mathcal C_\xi)\geq 1-\delta$ for a failure
probability $\delta\in(0,1)$. Fix a realization of the calibration
records, stage assignments, and selection randomness in
$\mathcal C_\xi$. We evaluate $J$ and $\Delta$ under the population
law with the realized call indices held fixed.

\emph{Step 1. Bounding increases in marginal gain.}
Recall from Definition~\ref{def:residual-dependence} that
\[
\Gamma_{2q}=
\max_{\substack{S\subseteq T\subseteq\mathcal E\\
 |T|\leq 2q-1,\ e\in\mathcal E\setminus T}}
I(A_e;A_{T\setminus S}\mid Y,U,A_S).
\]
Fix any admissible $S,T,e$ in this maximum. Write
$B=A_{T\setminus S}$ and $C=(U,A_S)$. The tuples
$(U,A_T)$ and $(C,B)$ contain the same indexed answers.
Thus
\[
\begin{aligned}
\Delta(e\mid T)
&=I(Y;A_e\mid C,B)\\
&=H(A_e\mid C,B)-H(A_e\mid Y,C,B),\\
\Delta(e\mid S)
&=I(Y;A_e\mid C)\\
&=H(A_e\mid C)-H(A_e\mid Y,C).
\end{aligned}
\]
Subtracting and regrouping the four entropies gives
\[
\begin{aligned}
&\Delta(e\mid T)-\Delta(e\mid S)\\
&=H(A_e\mid C,B)-H(A_e\mid Y,C,B)\\
&\quad-H(A_e\mid C)+H(A_e\mid Y,C)\\
&=\bigl[H(A_e\mid Y,C)-H(A_e\mid Y,C,B)\bigr]\\
&\quad-\bigl[H(A_e\mid C)-H(A_e\mid C,B)\bigr]\\
&=I(A_e;B\mid Y,C)-I(A_e;B\mid C)\\
&\leq I(A_e;B\mid Y,C)\\
&=I(A_e;A_{T\setminus S}\mid Y,U,A_S)\\
&\leq\Gamma_{2q}.
\end{aligned}
\]
The first inequality uses $I(A_e;B\mid C)\geq0$.
Adding $\Delta(e\mid S)$ to both sides yields
\[
\Delta(e\mid T)\leq\Delta(e\mid S)+\Gamma_{2q}.
\]

\emph{Step 2. Reducing the candidate set.}
Fix $t\in\{0,\ldots,q-1\}$. At step zero, every model has an
empty prefix of selected calls. Each update in
Eq.~\eqref{eq:d2g-update} appends the next index of one model
and leaves all other prefixes unchanged. Induction gives
\[
\begin{aligned}
Q_t&=\bigcup_{g\in\mathcal G}
 \{(g,r):1\leq r\leq n_g(Q_t)\},\\
|Q_t|&=\sum_{g\in\mathcal G}n_g(Q_t)=t .
\end{aligned}
\]
For a fixed $g\in\mathcal G$, let $k=n_g(Q_t)+1$. Then
\[
1\leq k\leq t+1\leq q,\qquad (g,k)\notin Q_t .
\]
For any unused call $(g,r)$, we have $r\geq k$. Exchange
indices $r$ and $k$ within model $g$, leaving all other indices
fixed. For $r=k$, use the identity permutation. All calls in
$Q_t$ remain fixed. Joint exchangeability
(Definition~\ref{def:joint-exchangeability}) gives the following
equality in distribution, denoted by $\stackrel d=$,
\[
(Y,U,A_{Q_t},A_{(g,r)})\stackrel d=
(Y,U,A_{Q_t},A_{(g,k)}).
\]
It follows that
\[
\begin{aligned}
\Delta((g,r)\mid Q_t)
&=I(Y;A_{(g,r)}\mid U,A_{Q_t})\\
&=I(Y;A_{(g,k)}\mid U,A_{Q_t})\\
&=\Delta(e_t(g)\mid Q_t).
\end{aligned}
\]
Let $M_t$ be the largest population gain among unused calls.
Grouping them by model yields
\[
\begin{aligned}
M_t
&=\max_{e\in\mathcal E\setminus Q_t}\Delta(e\mid Q_t)\\
&=\max_{g\in\mathcal G}
  \max_{n_g(Q_t)<r\leq q}\Delta((g,r)\mid Q_t)\\
&=\max_{g\in\mathcal G}\Delta(e_t(g)\mid Q_t)\geq0 .
\end{aligned}
\]

\emph{Step 3. Comparing the current and optimal allocations.}
Let $r_t=J(O)-J(Q_t)$ be the remaining utility gap for
$0\leq t\leq q$. For the fixed $t<q$, the chain rule gives
\[
\begin{aligned}
J(O\cup Q_t)
&=I(Y;A_O,A_{Q_t\setminus O}\mid U)\\
&=I(Y;A_O\mid U)\\
&\quad+I(Y;A_{Q_t\setminus O}\mid U,A_O)\\
&\geq I(Y;A_O\mid U)=J(O).
\end{aligned}
\]
Since $Q_t$ is feasible and $O$ is optimal,
\[
0\leq r_t\leq J(O\cup Q_t)-J(Q_t).
\]
Let $m=|O\setminus Q_t|$. We have $0\leq m\leq |O|\leq q$.
If $m=0$, then $O\cup Q_t=Q_t$, so $0\leq r_t\leq0$.

Suppose $m\geq1$. Enumerate the distinct elements of
$O\setminus Q_t$ as $o_1,\ldots,o_m$. Let $T_0=Q_t$ and
$T_i=T_{i-1}\cup\{o_i\}$ for $1\leq i\leq m$. Thus
$T_m=Q_t\cup O$. Since $o_i\notin T_{i-1}$,
\[
\begin{aligned}
|T_{i-1}|&=|Q_t|+i-1\\
&=t+i-1\\
&\leq(q-1)+(q-1)\\
&=2q-2\leq2q-1 .
\end{aligned}
\]
The first gain is exactly $\Delta(o_1\mid Q_t)$ because
$T_0=Q_t$. For $2\leq i\leq m$, Step~1 gives
\[
\begin{aligned}
\Delta(o_i\mid T_{i-1})
&\leq\Delta(o_i\mid Q_t)+\Gamma_{2q}\\
&\leq M_t+\Gamma_{2q}.
\end{aligned}
\]
An empty sum is zero, including when $m=1$. Telescoping gives
\[
\begin{aligned}
r_t
&\leq J(O\cup Q_t)-J(Q_t)\\
&=J(T_m)-J(T_0)\\
&=\sum_{i=1}^m[J(T_i)-J(T_{i-1})]\\
&=\sum_{i=1}^m\Delta(o_i\mid T_{i-1})\\
&=\Delta(o_1\mid Q_t)
  +\sum_{i=2}^m\Delta(o_i\mid T_{i-1})\\
&\leq M_t+\sum_{i=2}^m(M_t+\Gamma_{2q})\\
&=M_t+(m-1)M_t+(m-1)\Gamma_{2q}\\
&=mM_t+(m-1)\Gamma_{2q}\\
&\leq qM_t+(q-1)\Gamma_{2q}.
\end{aligned}
\]
The last inequality uses $m\leq q$ and $M_t,\Gamma_{2q}\geq0$.
For $m=0$ the same final bound holds since $r_t=0$. Hence
\[
\begin{aligned}
qM_t&\geq r_t-(q-1)\Gamma_{2q},\\
M_t&\geq\frac{r_t-(q-1)\Gamma_{2q}}{q}.
\end{aligned}
\]

\emph{Step 4. Accounting for score errors.}
Let $g_t^*$ maximize the population gain and let $g_t$ be the
model selected by \dalg{}. Thus
\[
\begin{aligned}
g_t^*&\in\arg\max_{g\in\mathcal G}\Delta(e_t(g)\mid Q_t),\\
g_t&\in\arg\max_{g\in\mathcal G}\widehat I_t(g).
\end{aligned}
\]
By the first choice, $\Delta(e_t(g_t^*)\mid Q_t)=M_t$.
By the second, $\widehat I_t(g_t)\geq\widehat I_t(g_t^*)$.
On $\mathcal C_\xi$, for every $g\in\mathcal G$,
\[
-\xi\leq\widehat I_t(g)-\Delta(e_t(g)\mid Q_t)\leq\xi .
\]
Applying the upper inequality at $g_t$ and the lower inequality
at $g_t^*$ yields
\[
\begin{aligned}
&J(Q_{t+1})-J(Q_t)\\
&=J(Q_t\cup\{e_t(g_t)\})-J(Q_t)\\
&=\Delta(e_t(g_t)\mid Q_t)\\
&\geq\widehat I_t(g_t)-\xi\\
&\geq\widehat I_t(g_t^*)-\xi\\
&\geq\Delta(e_t(g_t^*)\mid Q_t)-\xi-\xi\\
&=M_t-2\xi\\
&\geq\frac{r_t-(q-1)\Gamma_{2q}}{q}-2\xi\\
&=\frac{r_t-[(q-1)\Gamma_{2q}+2q\xi]}{q}.
\end{aligned}
\]

\emph{Step 5. Solving the recursion.}
Define the total penalty $P=(q-1)\Gamma_{2q}+2q\xi$ and the
contraction factor $\beta=1-1/q$. Since $q\geq1$, we have
$0\leq\beta<1$ and $1-\beta=1/q$. Step~4 gives, for every $t<q$,
\[
\begin{aligned}
r_{t+1}
&=J(O)-J(Q_{t+1})\\
&=J(O)-J(Q_t)-[J(Q_{t+1})-J(Q_t)]\\
&\leq r_t-(r_t-P)/q\\
&=(1-1/q)r_t+P/q\\
&=\beta r_t+(1-\beta)P .
\end{aligned}
\]
Subtracting $P$ yields
\[
\begin{aligned}
r_{t+1}-P
&\leq\beta r_t+(1-\beta)P-P\\
&=\beta r_t-\beta P\\
&=\beta(r_t-P).
\end{aligned}
\]
For $t=0$, this gives $r_1-P\leq\beta(r_0-P)$.
Suppose $r_t-P\leq\beta^t(r_0-P)$ for some $1\leq t<q$.
Since $\beta\geq0$,
\[
\begin{aligned}
r_{t+1}-P&\leq\beta(r_t-P)\\
&\leq\beta\bigl[\beta^t(r_0-P)\bigr]\\
&=\beta^{t+1}(r_0-P).
\end{aligned}
\]
Induction at $t=q$ yields
\[
\begin{aligned}
r_q-P&\leq\beta^q(r_0-P),\\
r_q&\leq\beta^q r_0+(1-\beta^q)P .
\end{aligned}
\]
For $q=1$, the base case gives $r_1\leq P=2\xi$ directly.
Since the empty tuple is constant,
\[
\begin{aligned}
J(Q_0)&=I(Y;A_\varnothing\mid U)\\
&=H(Y\mid U)-H(Y\mid U,A_\varnothing)\\
&=H(Y\mid U)-H(Y\mid U)=0,\\
r_0&=J(O)-J(Q_0)=J(O).
\end{aligned}
\]
Define $\alpha_q=1-\beta^q=1-(1-1/q)^q$. Hence
\[
\begin{aligned}
J(\widehat Q_q)&=J(Q_q)\\
&=J(O)-r_q\\
&\geq J(O)-\beta^q J(O)-(1-\beta^q)P\\
&=(1-\beta^q)J(O)-(1-\beta^q)P\\
&=(1-\beta^q)[J(O)-P]\\
&=\alpha_q[J(Q_q^*)-(q-1)\Gamma_{2q}-2q\xi].
\end{aligned}
\]
Let $\mathcal B$ be the event that this last lower bound holds.
We proved $\mathcal C_\xi\subseteq\mathcal B$, so
\[
\Pr(\mathcal B)\geq\Pr(\mathcal C_\xi)\geq1-\delta .
\]
This proves Eq.~\eqref{eq:d2g-guarantee}. Since $\Gamma_{2q}\geq0$
and $\alpha_q>0$, it also implies the looser bound
\[
\begin{aligned}
J(\widehat Q_q)
&\geq\alpha_q[J(Q_q^*)-q\Gamma_{2q}-2q\xi]\\
&=\alpha_q[J(Q_q^*)-q(\Gamma_{2q}+2\xi)] .
\end{aligned}
\]
This completes the proof.
\end{proof}

\section{Proof of Proposition~\ref{prop:greedy-failure}}
\label{app:proof-greedy-failure}

\begin{proof}
Fix an integer budget $q\geq2$ and a target ratio $\rho>0$.
Let $\mathcal G=\{1,\ldots,q+1\}$ be the model set,
$[q]=\{1,\ldots,q\}$ the draw indices per model,
and $\mathcal E=\mathcal G\times[q]$ the candidate calls.
All logarithms are natural.

\emph{Step 1. Constructing the question and label.}
Let $X=(X_1,\ldots,X_q)$ be the question, where the $X_g$ are
mutually independent bits with
$\Pr(X_g=0)=\Pr(X_g=1)=1/2$. Let $U$ be constant. Define the
label set $\mathcal Y=\{0,1\}^{q-1}$ and the correct answer
$Y=(Y_1,\ldots,Y_{q-1})$ by
\[
Y_j=X_1\oplus X_{j+1},\qquad 1\leq j\leq q-1 ,
\]
where $\oplus$ denotes addition modulo two. Thus
$|\mathcal Y|=2^{q-1}$. For any $x=(x_1,\ldots,x_q)\in\{0,1\}^q$,
\[
\Pr(X=x)=\prod_{g=1}^q\Pr(X_g=x_g)
=(1/2)^q=2^{-q}.
\]
Fix $g\in[q]$, a label $y=(y_1,\ldots,y_{q-1})\in\mathcal Y$,
and a bit $b\in\{0,1\}$. Given $Y=y$ and $X_g=b$, the only
possible input is obtained from
\[
\begin{aligned}
x_1&=
\begin{cases}
b,&g=1,\\
b\oplus y_{g-1},&2\leq g\leq q,
\end{cases}\\
x_{j+1}&=x_1\oplus y_j,\quad 1\leq j\leq q-1 .
\end{aligned}
\]
Indeed, $x_1\oplus x_{j+1}=x_1\oplus x_1\oplus y_j=y_j$.
For $g>1$, $x_g=b\oplus y_{g-1}\oplus y_{g-1}=b$.
The map $x\mapsto(y,x_g)$ is therefore bijective, so
\[
\begin{aligned}
\Pr(Y=y,X_g=b)&=2^{-q},\\
\Pr(Y=y)&=\sum_{b=0}^1\Pr(Y=y,X_g=b)\\
&=2\cdot 2^{-q}=2^{-(q-1)},\\
\Pr(Y=y)\Pr(X_g=b)&=2^{-(q-1)}\cdot\tfrac12\\
&=2^{-q}=\Pr(Y=y,X_g=b).
\end{aligned}
\]
Thus each $X_g$ is independent of the entire label $Y$.
Since $Y$ is uniform,
\[
\begin{aligned}
H(Y)
&=-\sum_{y\in\mathcal Y}\Pr(Y=y)\log\Pr(Y=y)\\
&=-2^{q-1}2^{-(q-1)}\log 2^{-(q-1)}\\
&=(q-1)\log 2 .
\end{aligned}
\]
In particular, for $b\in\{0,1\}$, there are $2^{q-2}$ labels
with first coordinate $b$. Hence
$\Pr(Y_1=b)=2^{q-2}2^{-(q-1)}=1/2$.

\emph{Step 2. Defining the models.}
Choose the one-to-one encoding
$\ell:\{0,1\}\to\mathcal Y$ with $\ell(b)=(b,0,\ldots,0)$
of length $q-1$. For $q=2$, identify $\ell(b)$ with $b$.
Let $p\in(0,1/2)$ be an error probability to be chosen in Step~6.
Let $W_1,\ldots,W_q$ be mutually independent bits, independent
of $X$, with $\Pr(W_r=1)=p$ for each $r\in[q]$. Define the noisy
bit $D_r=Y_1\oplus W_r$. For each $r\in[q]$, the parsed
answers are
\[
\begin{aligned}
A_{(g,r)}&=\ell(X_g),\quad 1\leq g\leq q,\\
A_{(q+1,r)}&=\ell(D_r).
\end{aligned}
\]
The last model can compute $D_r=X_1\oplus X_2\oplus W_r$
from its input and its own random draw. Each encoded bit is
recovered from the first coordinate of its label. Replacing
encoded bits by their underlying bits only relabels the outcomes,
so it preserves all entropies and mutual informations.

For each $g\in\mathcal G$, let $\pi_g$ be a permutation of $[q]$.
For $1\leq g\leq q$ we have
$A_{(g,\pi_g(r))}=\ell(X_g)=A_{(g,r)}$.
For the last model, write $\pi=\pi_{q+1}$. For any vector
$w=(w_1,\ldots,w_q)\in\{0,1\}^q$ and input $x$,
\[
\begin{aligned}
&\Pr\bigl((W_{\pi(r)})_{r=1}^q=w\mid X=x\bigr)\\
&=\prod_{r=1}^q\Pr(W_{\pi(r)}=w_r)\\
&=\prod_{r=1}^q p^{w_r}(1-p)^{1-w_r}\\
&=\Pr\bigl((W_r)_{r=1}^q=w\mid X=x\bigr).
\end{aligned}
\]
Given $X=x$, the label $Y$, the context $U$, and the first
$q$ models' answers are fixed. Applying the same function
$w_r\mapsto\ell(x_1\oplus x_2\oplus w_r)$ to each noise bit
preserves the displayed equality in law. Multiplying the
conditional probabilities by $\Pr(X=x)$ gives
\[
\begin{aligned}
&\bigl(X,Y,U,(A_{(g,r)})_{(g,r)\in\mathcal E}\bigr)\\
&\quad\stackrel d=
\bigl(X,Y,U,(A_{(g,\pi_g(r))})_{(g,r)\in\mathcal E}\bigr).
\end{aligned}
\]
Here $\stackrel d=$ means equality in distribution. This verifies
Definition~\ref{def:joint-exchangeability}.

\emph{Step 3. Computing the optimal utility and residual dependence.}
For any set $Q\subseteq\mathcal E$, let $A_Q$ collect its answers.
Since $U$ is constant,
\[
\begin{aligned}
J(Q)&=I(Y;A_Q\mid U)=I(Y;A_Q)\\
&=H(Y)-H(Y\mid A_Q)\leq H(Y).
\end{aligned}
\]
Consider the feasible allocation $Q^\circ=\{(g,1):g\in[q]\}$.
Its $q$ answers recover $X$ by decoding each $\ell(X_g)$.
As $Y$ is a function of $X$,
\[
\begin{aligned}
H(Y\mid A_{Q^\circ})&=H(Y\mid X)=0,\\
J(Q^\circ)&=H(Y)-H(Y\mid A_{Q^\circ})\\
&=H(Y)=(q-1)\log 2 .
\end{aligned}
\]
For an optimal allocation $Q_q^*$,
\[
H(Y)=J(Q^\circ)\leq J(Q_q^*)\leq H(Y).
\]
Hence $J(Q_q^*)=(q-1)\log 2>0$.

For the maximum $\Gamma_{2q}$ in
Definition~\ref{def:residual-dependence}, take any
$S\subseteq T\subseteq\mathcal E$ with $|T|\leq 2q-1$ and
$e\in\mathcal E\setminus T$. Each $A_e$ has at most two
possible values. Thus
\[
\begin{aligned}
&I(A_e;A_{T\setminus S}\mid Y,U,A_S)\\
&=H(A_e\mid Y,U,A_S)-H(A_e\mid Y,U,A_T)\\
&\leq H(A_e\mid Y,U,A_S)\\
&\leq H(A_e)\leq\log 2 .
\end{aligned}
\]
Taking the maximum gives $\Gamma_{2q}\leq\log2$.
For the reverse inequality, take $S=\varnothing$,
$T=\{(1,1)\}$, and $e=(2,1)$. These choices are admissible
since $q\geq2$, $|T|=1\leq2q-1$, and $e\notin T$.
Step~1 gives $H(X_2\mid Y)=H(X_2)=\log2$, while
$X_2=X_1\oplus Y_1$ gives $H(X_2\mid Y,X_1)=0$.
Therefore
\[
\begin{aligned}
\Gamma_{2q}
&\geq I(A_{(2,1)};A_{(1,1)}\mid Y,U)\\
&=I(X_2;X_1\mid Y)\\
&=H(X_2\mid Y)-H(X_2\mid Y,X_1)\\
&=\log 2-0=\log 2 .
\end{aligned}
\]
Combining the two inequalities proves
\[
\Gamma_{2q}=\log 2,\qquad J(Q_q^*)=(q-1)\Gamma_{2q}.
\]

\emph{Step 4. Gains of the first $q$ models.}
For $0\leq t\leq q$, let $D_{1:t}=(D_1,\ldots,D_t)$ be the
answers of the last model before encoding. Let
$R_t=\{(q+1,r):1\leq r\leq t\}$ be the set of its first $t$ calls.
For $t=0$, $D_{1:0}$ is the empty tuple and $R_0=\varnothing$.
For $0\leq t<q$, a history $d=(d_1,\ldots,d_t)\in\{0,1\}^t$,
and $b\in\{0,1\}$, define its likelihood
$L_b(d)=\Pr(D_{1:t}=d\mid Y_1=b)$. Let $k=\sum_{r=1}^t d_r$.
Each draw flips $Y_1$ independently with probability $p$, so
\[
\begin{aligned}
L_0(d)&=\prod_{r=1}^t p^{d_r}(1-p)^{1-d_r}\\
&=p^k(1-p)^{t-k}>0,\\
L_1(d)&=\prod_{r=1}^t(1-p)^{d_r}p^{1-d_r}\\
&=(1-p)^k p^{t-k}>0 .
\end{aligned}
\]
The empty product equals one. For $g\in[q]$ and $a\in\{0,1\}$,
the noise is independent of $X$, so
\[
\begin{aligned}
&\Pr(X_g=a,Y=y,D_{1:t}=d)\\
&=\Pr(X_g=a,Y=y)L_{y_1}(d)\\
&=\Pr(X_g=a)\Pr(Y=y)L_{y_1}(d)\\
&=\Pr(X_g=a)\Pr(Y=y,D_{1:t}=d).
\end{aligned}
\]
Every $(y,d)$ has positive probability. Dividing by
$\Pr(Y=y,D_{1:t}=d)$ gives
\[
\Pr(X_g=a\mid Y=y,D_{1:t}=d)=\tfrac12 .
\]
Averaging over $y$ conditional on $d$ gives
\[
\begin{aligned}
\Pr(X_g=a\mid D_{1:t}=d)
&=\sum_{y\in\mathcal Y}\tfrac12\Pr(Y=y\mid D_{1:t}=d)\\
&=\tfrac12 .
\end{aligned}
\]
Recalling $\Delta(e\mid S)=I(Y;A_e\mid U,A_S)$,
we obtain for every $g\in[q]$
\[
\begin{aligned}
&\Delta((g,1)\mid R_t)\\
&=I(Y;X_g\mid D_{1:t})\\
&=H(X_g\mid D_{1:t})-H(X_g\mid Y,D_{1:t})\\
&=\log 2-\log 2=0 .
\end{aligned}
\]

\emph{Step 5. The last model has strictly positive gain.}
For the same $t$ and $d$, let $\mu_t(d)=\Pr(D_{1:t}=d)$ and
$s_t(d)=\Pr(Y_1=1\mid D_{1:t}=d)$. Total probability and
Bayes' rule yield
\[
\begin{aligned}
\mu_t(d)
&=\sum_{b=0}^1\Pr(Y_1=b)L_b(d)\\
&=\tfrac12[L_0(d)+L_1(d)]>0,\\
s_t(d)
&=\frac{\Pr(Y_1=1,D_{1:t}=d)}{\mu_t(d)}\\
&=\frac{\tfrac12 L_1(d)}{\tfrac12[L_0(d)+L_1(d)]}\\
&=\frac{L_1(d)}{L_0(d)+L_1(d)}\in(0,1).
\end{aligned}
\]
The next noise bit $W_{t+1}$ is independent of $(Y,D_{1:t})$.
Let $v_t(d)=\Pr(D_{t+1}=1\mid D_{1:t}=d)$. Conditioning on
$Y_1$ gives
\[
\begin{aligned}
v_t(d)
&=\Pr(W_{t+1}=1)[1-s_t(d)]\\
&\quad+\Pr(W_{t+1}=0)s_t(d)\\
&=p[1-s_t(d)]+(1-p)s_t(d)\\
&=p+(1-2p)s_t(d).
\end{aligned}
\]
Since $1-2p>0$ and $0<s_t(d)<1$,
\[
p<v_t(d)<p+(1-2p)=1-p .
\]
Let $h(z)=-z\log z-(1-z)\log(1-z)$ denote binary
entropy for $0\leq z\leq1$, with $0\log0=0$. For $0<z<1$,
\[
\begin{aligned}
h'(z)&=\log(1-z)-\log z,\\
h''(z)&=-\frac{1}{1-z}-\frac1z
       =-\frac1{z(1-z)}<0 .
\end{aligned}
\]
Thus $h$ is strictly concave, with maximum
$h(1/2)=\log 2$ since $h'(1/2)=0$. As $h(1-p)=h(p)$,
strict concavity gives
\[
\begin{aligned}
h(v_t(d))
&=h\bigl((1-s_t(d))p+s_t(d)(1-p)\bigr)\\
&>(1-s_t(d))h(p)+s_t(d)h(1-p)\\
&=(1-s_t(d)+s_t(d))h(p)=h(p).
\end{aligned}
\]
Let sums over $d$ range over $\{0,1\}^t$. Using
$\sum_d\mu_t(d)=1$ and $\mu_t(d)>0$,
\[
\begin{aligned}
h(p)&=\sum_d\mu_t(d)h(p)\\
&<\sum_d\mu_t(d)h(v_t(d))\\
&=H(D_{t+1}\mid D_{1:t})\\
&\leq\sum_d\mu_t(d)\log 2=\log 2 .
\end{aligned}
\]
Conditional on $Y$, the map $W_{t+1}\mapsto Y_1\oplus W_{t+1}$
is a bijection. Independence of the new noise bit gives
\[
\begin{aligned}
&H(D_{t+1}\mid Y,D_{1:t})\\
&=H(Y_1\oplus W_{t+1}\mid Y,D_{1:t})\\
&=H(W_{t+1}\mid Y,D_{1:t})\\
&=H(W_{t+1})=h(p).
\end{aligned}
\]
Define $G_t$ to be the gain of the next call to model $q+1$
after the calls in $R_t$. Then
\[
\begin{aligned}
G_t&=\Delta((q+1,t+1)\mid R_t)\\
&=I(Y;D_{t+1}\mid D_{1:t})\\
&=H(D_{t+1}\mid D_{1:t})\\
&\quad-H(D_{t+1}\mid Y,D_{1:t})\\
&=H(D_{t+1}\mid D_{1:t})-h(p).
\end{aligned}
\]
Subtracting $h(p)$ from the preceding entropy bounds yields
\[
0<G_t\leq\log 2-h(p),\qquad 0\leq t<q .
\]

\emph{Step 6. The greedy allocation and its approximation ratio.}
Let $Q_t$ denote the allocation after $t$ greedy steps with
exact scores. Initially, $Q_0=\varnothing=R_0$. If $Q_t=R_t$
for any $0\leq t<q$, then Steps~4 and~5 give
\[
\begin{aligned}
\max_{g\in[q]}\Delta((g,1)\mid Q_t)&=0,\\
\Delta((q+1,t+1)\mid Q_t)&=G_t>0 .
\end{aligned}
\]
The unique maximizing model is $q+1$. Hence
\[
\begin{aligned}
Q_{t+1}&=Q_t\cup\{(q+1,t+1)\}\\
&=R_t\cup\{(q+1,t+1)\}=R_{t+1}.
\end{aligned}
\]
By induction, $\widehat Q_q=Q_q=R_q$. Since $J(R_0)=0$,
\[
\begin{aligned}
J(\widehat Q_q)
&=J(R_q)-J(R_0)\\
&=\sum_{t=0}^{q-1}\bigl[J(R_{t+1})-J(R_t)\bigr]\\
&=\sum_{t=0}^{q-1}G_t\\
&\leq\sum_{t=0}^{q-1}[\log 2-h(p)]\\
&=q[\log 2-h(p)] .
\end{aligned}
\]
To choose $p$ explicitly through the entropy equation, let
\[
\varepsilon=\frac{(q-1)\log 2}{2q}\min\{\rho,1\}.
\]
Because $q\geq2$ and $\rho>0$,
\[
0<\varepsilon\leq\frac{q-1}{2q}\log 2<\log 2 .
\]
The function $h$ is continuous on $[0,1/2]$, with
$h(0)=0$ and $h(1/2)=\log 2$. Thus
$0<\log 2-\varepsilon<\log 2$ ensures the existence of a
$p\in(0,1/2)$ such that $h(p)=\log 2-\varepsilon$.
With this choice,
\[
\begin{aligned}
\frac{J(\widehat Q_q)}{J(Q_q^*)}
&\leq\frac{q[\log 2-h(p)]}{(q-1)\log 2}\\
&=\frac{q\varepsilon}{(q-1)\log 2}\\
&=\frac{q}{(q-1)\log 2}
  \frac{(q-1)\log 2}{2q}\min\{\rho,1\}\\
&=\tfrac12\min\{\rho,1\}\\
&\leq\tfrac12\rho<\rho .
\end{aligned}
\]

\emph{Step 7. Sharpness of the dependence coefficient.}
Fix $q\geq2$ and let $c<q-1$ be a proposed replacement for
$q-1$ in Eq.~\eqref{eq:d2g-guarantee}. Keep the factor
$\alpha_q=1-(1-1/q)^q>0$ fixed. Exact scores give $\xi=0$,
and the score condition holds with probability one. The greedy
allocation is deterministic because every maximizing model is
unique. The proposed guarantee would therefore imply
\[
\begin{aligned}
\frac{J(\widehat Q_q)}{J(Q_q^*)}
&\geq\alpha_q\frac{J(Q_q^*)-c\Gamma_{2q}}{J(Q_q^*)}\\
&=\alpha_q\left(1-\frac{c\Gamma_{2q}}{J(Q_q^*)}\right)\\
&=\alpha_q\left(1-\frac{c\Gamma_{2q}}
                         {(q-1)\Gamma_{2q}}\right)\\
&=\alpha_q\left(1-\frac{c}{q-1}\right)>0 .
\end{aligned}
\]
Take $\rho=\frac12\alpha_q(1-c/(q-1))>0$ in Step~6.
The proposed lower bound is $2\rho$, but Step~6 gives a ratio
strictly below $\rho$. This contradiction proves that the
coefficient $q-1$ cannot be decreased uniformly over the
finite-label instances in the theorem.
\end{proof}

\noindent\textit{Numerical specialization to the two-switch example.}
Set $q=2$ and $p=0.4$ in the construction. Then
$Y=Y_1=X_1\oplus X_2$ and model~3 answers correctly with
probability $1-p=0.6$ on each draw. As $Y$ is uniform,
\[
\begin{aligned}
\Pr(D_1=1)
&=\tfrac12 p+\tfrac12(1-p)=\tfrac12,\\
H(D_1)&=h(1/2)=\log 2,\\
G_0&=H(D_1)-H(D_1\mid Y)\\
&=\log 2-h(0.4)\approx0.02013551 .
\end{aligned}
\]
For either bit $b\in\{0,1\}$, the two calls agree on $b$ if
both are correct with $Y=b$ or both are wrong with $Y=1-b$.
Independence of $W_1$ and $W_2$ gives
\[
\begin{aligned}
\Pr(D_1=b,D_2=b)
&=\tfrac12(1-p)^2+\tfrac12p^2,\\
\Pr(D_2=b\mid D_1=b)
&=\frac{\tfrac12[(1-p)^2+p^2]}{1/2}\\
&=0.6^2+0.4^2=0.52 .
\end{aligned}
\]
Since $h(0.52)=h(0.48)$,
\[
\begin{aligned}
H(D_2\mid D_1)
&=\sum_{b=0}^1\Pr(D_1=b)h(0.52)\\
&=h(0.52),\\
G_1&=H(D_2\mid D_1)-H(D_2\mid Y,D_1)\\
&=h(0.52)-h(0.4)\approx0.01933530 .
\end{aligned}
\]
Thus the two information utilities in nats and their ratio are
\[
\begin{aligned}
J(\widehat Q_2)&=G_0+G_1\\
&=\log2+h(0.52)-2h(0.4)\\
&\approx0.03947081,\\
J(Q_2^*)&=(2-1)\log2\approx0.69314718,\\
\frac{J(\widehat Q_2)}{J(Q_2^*)}
&=\frac{\log2+h(0.52)-2h(0.4)}{\log2}\\
&\approx0.05694435\approx5.69\%.
\end{aligned}
\]

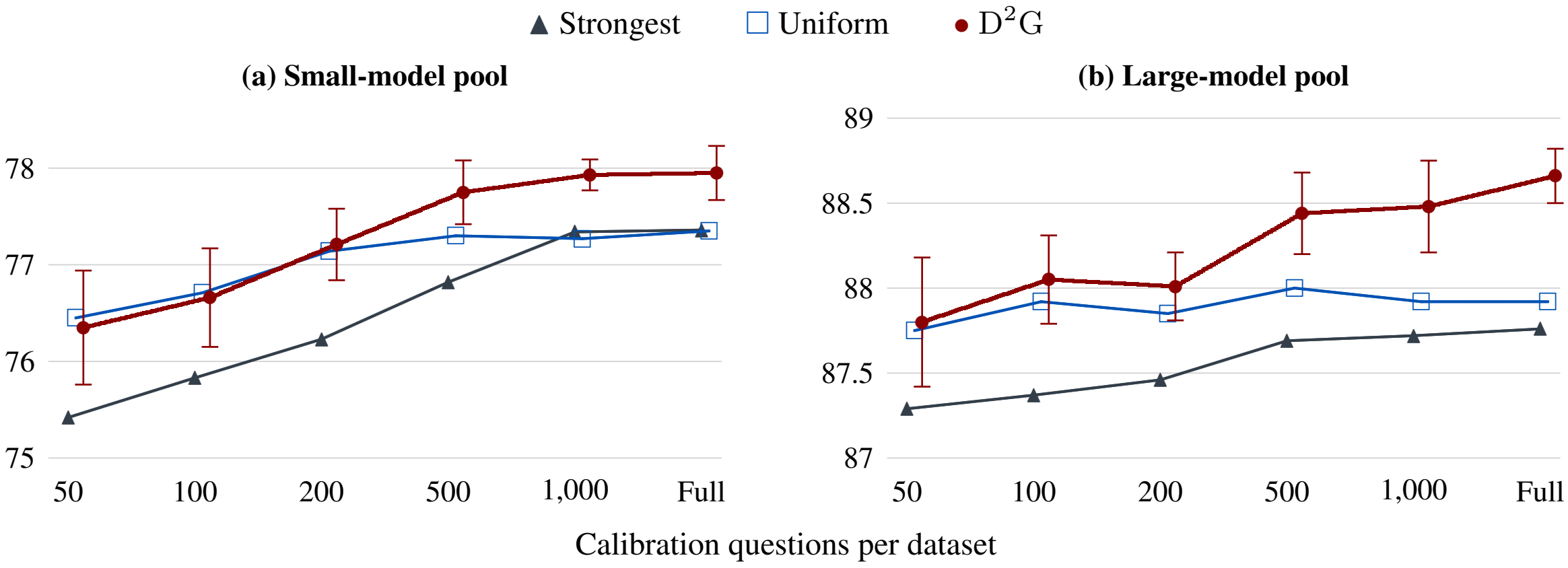
\begin{figure*}[!tp]
\centering
\small
\setlength{\unitlength}{1pt}
\definecolor{calStrong}{RGB}{51,62,74}
\definecolor{calUniform}{RGB}{0,82,180}
\definecolor{calGreedy}{RGB}{139,0,0}
\newcommand{\calStrong}{\makebox(0,0){\scriptsize$\blacktriangle$}}
\newcommand{\calUniform}{\makebox(0,0){\scriptsize$\square$}}
\newcommand{\calGreedy}{\circle*{4.2}}
\newcommand{\calTick}[2]{\put(#1,5){\makebox(0,0){\footnotesize #2}}}
\newcommand{\calTicks}{%
  \calTick{29}{50}\calTick{67}{100}\calTick{105}{200}%
  \calTick{143}{500}\calTick{181}{1,000}\calTick{219}{Full}}
\newcommand{\calGrid}[2]{%
  \put(19,#1){\makebox(0,0)[r]{\footnotesize #2}}%
  \put(23,#1){\color[gray]{0.82}\linethickness{0.35pt}\line(1,0){202}}}
\newcommand{\calError}[3]{%
  \put(#1,#2){\linethickness{0.55pt}\line(0,1){#3}%
    \makebox(0,0){\rule{5pt}{0.55pt}}%
    \raisebox{#3pt}[0pt][0pt]{\makebox(0,0){\rule{5pt}{0.55pt}}}}}
\textcolor{calStrong}{$\blacktriangle$} Strongest\qquad
\textcolor{calUniform}{$\square$} Uniform\qquad
\textcolor{calGreedy}{$\bullet$} \dalg{}\par
\smallskip
\resizebox{0.485\textwidth}{!}{%
\begin{picture}(237,136)
\put(121,129){\makebox(0,0){\small\bfseries (a) Small-model pool}}
\calTicks
\calGrid{15}{75}
\calGrid{44}{76}
\calGrid{73}{77}
\calGrid{102}{78}
{\color{calStrong}\linethickness{0.8pt}
\qbezier(29,27.18)(48,33.13)(67,39.07)
\qbezier(67,39.07)(86,44.87)(105,50.67)
\qbezier(105,50.67)(124,59.23)(143,67.78)
\qbezier(143,67.78)(162,75.32)(181,82.86)
\qbezier(181,82.86)(200,83.15)(219,83.44)
\put(29,27.18){\calStrong}\put(67,39.07){\calStrong}\put(105,50.67){\calStrong}
\put(143,67.78){\calStrong}\put(181,82.86){\calStrong}\put(219,83.44){\calStrong}
}
{\color{calUniform}\linethickness{0.8pt}
\qbezier(29,57.05)(48,60.82)(67,64.59)
\qbezier(67,64.59)(86,70.83)(105,77.06)
\qbezier(105,77.06)(124,79.38)(143,81.7)
\qbezier(143,81.7)(162,81.27)(181,80.83)
\qbezier(181,80.83)(200,81.99)(219,83.15)
\put(29,57.05){\calUniform}\put(67,64.59){\calUniform}\put(105,77.06){\calUniform}
\put(143,81.7){\calUniform}\put(181,80.83){\calUniform}\put(219,83.15){\calUniform}
}
{\color{calGreedy}\linethickness{1.1pt}
\calError{29}{37.04}{34.22}
\calError{67}{48.35}{29.58}
\calError{105}{68.36}{21.46}
\calError{143}{85.18}{19.14}
\calError{181}{95.33}{9.28}
\calError{219}{92.43}{16.24}
\qbezier(29,54.15)(48,58.64)(67,63.14)
\qbezier(67,63.14)(86,71.12)(105,79.09)
\qbezier(105,79.09)(124,86.92)(143,94.75)
\qbezier(143,94.75)(162,97.36)(181,99.97)
\qbezier(181,99.97)(200,100.26)(219,100.55)
\put(29,54.15){\calGreedy}\put(67,63.14){\calGreedy}\put(105,79.09){\calGreedy}
\put(143,94.75){\calGreedy}\put(181,99.97){\calGreedy}\put(219,100.55){\calGreedy}
}
\end{picture}%
}\hfill
\resizebox{0.485\textwidth}{!}{%
\begin{picture}(237,136)
\put(121,129){\makebox(0,0){\small\bfseries (b) Large-model pool}}
\calTicks
\calGrid{15}{87}
\calGrid{40.5}{87.5}
\calGrid{66}{88}
\calGrid{91.5}{88.5}
\calGrid{117}{89}
{\color{calStrong}\linethickness{0.8pt}
\qbezier(29,29.79)(48,31.83)(67,33.87)
\qbezier(67,33.87)(86,36.16)(105,38.46)
\qbezier(105,38.46)(124,44.33)(143,50.19)
\qbezier(143,50.19)(162,50.95)(181,51.72)
\qbezier(181,51.72)(200,52.74)(219,53.76)
\put(29,29.79){\calStrong}\put(67,33.87){\calStrong}\put(105,38.46){\calStrong}
\put(143,50.19){\calStrong}\put(181,51.72){\calStrong}\put(219,53.76){\calStrong}
}
{\color{calUniform}\linethickness{0.8pt}
\qbezier(29,53.25)(48,57.59)(67,61.92)
\qbezier(67,61.92)(86,60.14)(105,58.35)
\qbezier(105,58.35)(124,62.17)(143,66)
\qbezier(143,66)(162,63.96)(181,61.92)
\qbezier(181,61.92)(200,61.92)(219,61.92)
\put(29,53.25){\calUniform}\put(67,61.92){\calUniform}\put(105,58.35){\calUniform}
\put(143,66){\calUniform}\put(181,61.92){\calUniform}\put(219,61.92){\calUniform}
}
{\color{calGreedy}\linethickness{1.1pt}
\calError{29}{36.42}{38.76}
\calError{67}{55.29}{26.52}
\calError{105}{56.31}{20.4}
\calError{143}{76.2}{24.48}
\calError{181}{76.71}{27.54}
\calError{219}{91.5}{16.32}
\qbezier(29,55.8)(48,62.17)(67,68.55)
\qbezier(67,68.55)(86,67.53)(105,66.51)
\qbezier(105,66.51)(124,77.47)(143,88.44)
\qbezier(143,88.44)(162,89.46)(181,90.48)
\qbezier(181,90.48)(200,95.07)(219,99.66)
\put(29,55.8){\calGreedy}\put(67,68.55){\calGreedy}\put(105,66.51){\calGreedy}
\put(143,88.44){\calGreedy}\put(181,90.48){\calGreedy}\put(219,99.66){\calGreedy}
}
\end{picture}%
}\par
\smallskip
Calibration questions per dataset
\caption{Mean accuracy (\%) across eight datasets at six calibration
sizes. Points average ten runs. Vertical bars show one standard
deviation on either side of the \dalg{} mean. The panels use
different vertical scales.}
\label{fig:calibration-size}
\end{figure*}

\section{Additional Experiments and Analysis}
\label{app:additional-experiments}

In this section, we examine how much labeled data \dalg{} needs, how consistently it allocates calls, and how well the learned allocation and aggregator transfer to new subjects and datasets. We reuse the response banks from Section~\ref{sec:setup} and keep the budget at four calls per test question. Each repeated experiment uses ten calibration runs on the same test questions and cached responses. Variation across runs therefore reflects recalibration with the available responses. We report accuracy and macro-F1 as percentages and differences in percentage points. Across datasets, we weight the eight benchmarks equally.

\subsection{Sensitivity to Calibration Size}
\label{app:calibration-size}

We vary the number of labeled questions per dataset from 50 to the full calibration set (1,118 for ARC-Challenge and 1,500 for each other dataset). In each run, we sample calibration questions, select the strongest model again, and relearn the \dalg{} allocation. We fit a separate 19-parameter residual aggregator for Strongest, Uniform, and \dalg{}. At full size, all runs use the same questions but randomly reassign them to the four greedy stages. The main results in Table~\ref{tab:main-results} use one fixed assignment.

Figure~\ref{fig:calibration-size} shows that the advantage of learning call counts over querying each model once depends on the amount of calibration data. In the small pool, Uniform leads \dalg{} by 0.10 and 0.05 points at 50 and 100 questions, respectively. At 500 questions, \dalg{} leads Uniform by 0.45 points in the small pool and 0.44 in the large pool. At this size, \dalg{} exceeds both baselines in eight-dataset mean accuracy in every run in each pool.

Table~\ref{tab:calibration-size} shows that 500 questions per dataset is the smallest size tested at which both metrics fall within 0.5 points of their full-calibration means in both pools. The accuracy gaps are below 0.25 points. With four draws from each of four models, the corresponding calibration bank contains 64,000 responses per pool, a reduction of 65.57\% from 185,888. This comparison reflects the data needed to learn the allocation and fit the aggregator together.

\begin{table*}[!tp]
\centering
\small
\setlength{\tabcolsep}{2pt}
\renewcommand{\arraystretch}{1.06}
\definecolor{DTwoBestRed}{RGB}{139,0,0}
\definecolor{DTwoSecondBlue}{RGB}{0,82,204}
\newcommand{\bestscore}[1]{\textcolor{DTwoBestRed}{\textbf{#1}}}
\newcommand{\secondscore}[1]{\textcolor{DTwoSecondBlue}{\textbf{#1}}}
\begin{tabular*}{\textwidth}{@{\extracolsep{\fill}}lrccccrr@{}}
\toprule
& & \multicolumn{3}{c}{Accuracy / macro-F1 (\%)}
& \multicolumn{3}{c}{\dalg{} accuracy (points)} \\
\cmidrule(lr){3-5}\cmidrule(lr){6-8}
Pool & Size & Strongest & Uniform & \dalg{} & SD
& $\Delta$ Strongest & $\Delta$ Uniform \\
\midrule
Small & 50
& 75.42 / \secondscore{75.17} &
  \bestscore{76.45} / \bestscore{76.11} &
  \secondscore{76.35} / \bestscore{76.11}
& 0.59 & $+0.93$ & $-0.10$ \\
      & 100
& 75.83 / 75.50 &
  \bestscore{76.71} / \bestscore{76.44} &
  \secondscore{76.66} / \secondscore{76.35}
& 0.51 & $+0.82$ & $-0.05$ \\
      & 200
& 76.23 / 76.00 &
  \secondscore{77.14} / \secondscore{76.94} &
  \bestscore{77.21} / \bestscore{77.06}
& 0.37 & $+0.97$ & $+0.07$ \\
      & 500
& 76.82 / 76.55 &
  \secondscore{77.30} / \secondscore{77.11} &
  \bestscore{77.75} / \bestscore{77.49}
& 0.33 & $+0.93$ & $+0.45$ \\
      & 1,000
& \secondscore{77.34} / \secondscore{77.19} &
  77.27 / 77.08 &
  \bestscore{77.93} / \bestscore{77.77}
& 0.16 & $+0.60$ & $+0.66$ \\
      & Full
& \secondscore{77.36} / \secondscore{77.21} &
  77.35 / 77.16 &
  \bestscore{77.95} / \bestscore{77.76}
& 0.28 & $+0.59$ & $+0.60$ \\
\midrule
Large & 50
& 87.29 / 87.19 &
  \secondscore{87.75} / \secondscore{87.58} &
  \bestscore{87.80} / \bestscore{87.66}
& 0.38 & $+0.51$ & $+0.06$ \\
      & 100
& 87.37 / 87.26 &
  \secondscore{87.92} / \secondscore{87.75} &
  \bestscore{88.05} / \bestscore{87.92}
& 0.26 & $+0.68$ & $+0.13$ \\
      & 200
& 87.46 / 87.34 &
  \secondscore{87.85} / \secondscore{87.68} &
  \bestscore{88.01} / \bestscore{87.89}
& 0.20 & $+0.55$ & $+0.16$ \\
      & 500
& 87.69 / 87.59 &
  \secondscore{88.00} / \secondscore{87.83} &
  \bestscore{88.44} / \bestscore{88.32}
& 0.24 & $+0.74$ & $+0.44$ \\
      & 1,000
& 87.72 / 87.60 &
  \secondscore{87.92} / \secondscore{87.75} &
  \bestscore{88.48} / \bestscore{88.38}
& 0.27 & $+0.76$ & $+0.56$ \\
      & Full
& 87.76 / 87.65 &
  \secondscore{87.92} / \secondscore{87.75} &
  \bestscore{88.66} / \bestscore{88.56}
& 0.16 & $+0.90$ & $+0.75$ \\
\bottomrule
\end{tabular*}
\caption{Sensitivity to calibration size. SD is the standard
deviation of the eight-dataset mean accuracy of \dalg{} across
ten runs. Each $\Delta$ is the mean accuracy of \dalg{} minus
that of the named baseline, computed before rounding. Dark red
and blue mark the best and second-best distinct scores for each
metric within a row, including ties.}
\label{tab:calibration-size}
\end{table*}

\subsection{Allocation Stability and Estimation Sparsity}
\label{app:allocation-stability}

For each dataset, pool, and calibration size, we compare all 45 pairs of the ten runs. Two runs agree on the first call if they select the same model first. They agree on the allocation if every model receives the same number of calls, regardless of selection order. For example, selecting models A, B, A, C and B, A, C, A gives the same allocation but different first calls. We average each agreement rate across datasets. Pairs that share a run are dependent.

\begin{table}[!htbp]
\centering
\small
\setlength{\tabcolsep}{2pt}
\begin{tabular*}{\columnwidth}{@{\extracolsep{\fill}}lrrrr@{}}
\toprule
& \multicolumn{2}{c}{Small pool} & \multicolumn{2}{c}{Large pool} \\
\cmidrule(lr){2-3}\cmidrule(lr){4-5}
Size & First & Counts & First & Counts \\
\midrule
50 & 30.28 & 4.72 & 47.22 & 10.83 \\
100 & 40.00 & 7.78 & 37.50 & 7.22 \\
200 & 48.06 & 6.39 & 46.94 & 8.33 \\
500 & 73.89 & 12.78 & 47.22 & 11.11 \\
1,000 & 86.94 & 19.17 & 55.83 & 18.06 \\
Full & 93.06 & 15.56 & 70.00 & 28.33 \\
\bottomrule
\end{tabular*}
\caption{Pairwise agreement (\%) on the first model selected
(First) and on all four per-model call counts (Counts).}
\label{tab:allocation-stability}
\end{table}

Table~\ref{tab:allocation-stability} shows that runs agree more often on the first model than on the final allocation. With all calibration questions, first-call agreement reaches 93.06\% in the small pool and 70.00\% in the large pool. The corresponding rates for the final counts are 15.56\% and 28.33\%. Requiring the entire sequence to match reduces them to 6.94\% and 8.89\%. Despite this variation, the standard deviations of mean accuracy are only 0.28 and 0.16 points (Table~\ref{tab:calibration-size}). Thus, similar average scores across runs can coexist with different choices of which models
to sample repeatedly.

\begin{table}[!htbp]
\centering
\small
\setlength{\tabcolsep}{1.5pt}
\begin{tabular*}{\columnwidth}{@{\extracolsep{\fill}}lcccc@{}}
\toprule
Size & Stage 1 & Stage 2 & Stage 3 & Stage 4 \\
\midrule
50 & 0.6/0.6 & 9.8/6.2 & 52.0/29.5 & 68.9/39.4 \\
100 & 2.5/2.5 & 5.9/2.2 & 44.1/32.1 & 66.4/42.0 \\
200 & 3.1/3.1 & 4.0/2.0 & 41.7/36.9 & 66.6/53.9 \\
500 & 8.8/8.8 & 2.2/5.5 & 28.7/39.2 & 60.2/56.9 \\
1,000 & 11.2/11.2 & 2.5/5.2 & 16.3/32.4 & 49.5/56.1 \\
Full & 6.2/6.2 & 6.4/8.7 & 10.1/27.0 & 42.5/53.4 \\
\bottomrule
\end{tabular*}
\caption{Percentage of observed contexts containing a single
question at each greedy stage. Each cell reports the small pool
followed by the large pool. The denominator counts distinct
observed contexts at that stage.}
\label{tab:context-sparsity}
\end{table}

Table~\ref{tab:context-sparsity} examines how much evidence is available to compare later calls. At the first stage, we group questions by option count alone. At each subsequent stage, we also require the same answers to all previously selected calls. With full calibration, 42.5\% and 53.4\% of the distinct fourth-stage contexts contain just one question in the small and large pools. These contexts account for only 7.63\% and 5.52\% of the questions at that stage. Under the symmetric smoothing in Appendix~\ref{app:cmi-estimator}, a context with one question contributes equally to every candidate because changing the candidate answer only permutes the columns of its count table.

\subsection{Calibration Across Subjects}
\label{app:subject-transfer}

We ask how much calibration data from a particular MMLU subject helps on that subject's test questions. We treat each of the 57 subjects as the target in turn and fit the methods separately for each target. Of the 1,000 calibration questions in each fit, we include all available questions from the target subject, just two, or none. Questions from other subjects fill the remaining slots. In each run, we pool predictions from all 57 target subjects before scoring the 14,042 MMLU test questions.

\begin{table*}[!tp]
\centering
\small
\setlength{\tabcolsep}{2pt}
\renewcommand{\arraystretch}{1.06}
\definecolor{DTwoBestRed}{RGB}{139,0,0}
\definecolor{DTwoSecondBlue}{RGB}{0,82,204}
\newcommand{\bestscore}[1]{\textcolor{DTwoBestRed}{\textbf{#1}}}
\newcommand{\secondscore}[1]{\textcolor{DTwoSecondBlue}{\textbf{#1}}}
\begin{tabular*}{\textwidth}{@{\extracolsep{\fill}}llccccr@{}}
\toprule
& & \multicolumn{3}{c}{Accuracy / macro-F1 (\%)}
& \multicolumn{2}{c}{\dalg{} accuracy (points)} \\
\cmidrule(lr){3-5}\cmidrule(lr){6-7}
Pool & Target questions & Strongest & Uniform & \dalg{} & SD
& $\Delta$ vs.\ All \\
\midrule
Small & All
& \bestscore{74.09} / \bestscore{74.15} &
  72.78 / 72.69 &
  \secondscore{74.05} / \secondscore{73.99}
& 0.15 & -- \\
      & Two
& \bestscore{74.09} / \bestscore{74.15} &
  72.67 / 72.58 &
  \secondscore{73.95} / \secondscore{73.89}
& 0.23 & $-0.10$ \\
      & None
& \bestscore{74.09} / \bestscore{74.15} &
  72.66 / 72.56 &
  \secondscore{73.95} / \secondscore{73.89}
& 0.19 & $-0.10$ \\
\midrule
Large & All
& 83.77 / 83.75 &
  \secondscore{85.33} / \secondscore{85.26} &
  \bestscore{85.61} / \bestscore{85.55}
& 0.16 & -- \\
      & Two
& 83.14 / 83.16 &
  \secondscore{85.27} / \secondscore{85.20} &
  \bestscore{85.52} / \bestscore{85.45}
& 0.19 & $-0.09$ \\
      & None
& 83.04 / 83.05 &
  \secondscore{85.29} / \secondscore{85.23} &
  \bestscore{85.53} / \bestscore{85.46}
& 0.19 & $-0.08$ \\
\bottomrule
\end{tabular*}
\caption{MMLU performance over ten runs with 1,000 calibration
questions per target subject. All includes every available
calibration question from that subject. SD measures variation
across runs, and $\Delta$ compares \dalg{} with its own score
under All. Colors follow Table~\ref{tab:calibration-size}.}
\label{tab:subject-transfer}
\end{table*}

Table~\ref{tab:subject-transfer} shows that excluding the target
subject lowers the pooled accuracy of \dalg{} by 0.10 points
in the small pool and 0.08 in the large pool. Including two
target questions changes accuracy by at most 0.01 points relative
to including none. Strongest leads in the small pool under all
three conditions, while \dalg{} leads in the large pool. Overall,
replacing the target subject's examples with questions from other
MMLU subjects has little effect on the pooled score of \dalg{}.

\subsection{Calibration with Missing Answer Positions}
\label{app:missing-labels}

We next vary which option positions occur as correct answers during calibration. For each position A through D, we exclude every MMLU calibration question with that correct position and sample 1,000 questions from the remaining positions. A separate reference condition samples 1,000 questions with all positions represented. We relearn the allocation and refit the aggregator in each run. All four positions remain valid model outputs, and the test set stays fixed.

\begin{table*}[!tp]
\centering
\small
\setlength{\tabcolsep}{3pt}
\renewcommand{\arraystretch}{1.05}
\begin{tabular*}{\textwidth}{@{\extracolsep{\fill}}lccrrr@{}}
\toprule
& & \multicolumn{2}{c}{All MMLU test questions}
& \multicolumn{2}{c}{Test questions with the omitted gold position} \\
\cmidrule(lr){3-4}\cmidrule(lr){5-6}
Pool & Omitted & Accuracy / macro-F1 & $\Delta$ Acc.
& All positions & One omitted \\
\midrule
Small & None & 74.13 / 74.04 & -- & -- & -- \\
      & A & 74.00 / 73.92 & $-0.13$ & 68.90 & 68.72 \\
      & B & 73.75 / 73.70 & $-0.38$ & 76.78 & 76.34 \\
      & C & 73.62 / 73.54 & $-0.51$ & 76.97 & 76.21 \\
      & D & 73.63 / 73.55 & $-0.51$ & 73.48 & 71.53 \\
\midrule
Large & None & 85.13 / 85.07 & -- & -- & -- \\
      & A & 85.61 / 85.55 & $+0.48$ & 81.52 & 82.17 \\
      & B & 85.75 / 85.69 & $+0.62$ & 85.63 & 85.99 \\
      & C & 85.52 / 85.46 & $+0.39$ & 87.69 & 87.74 \\
      & D & 85.30 / 85.24 & $+0.16$ & 85.33 & 85.63 \\
\bottomrule
\end{tabular*}
\caption{Mean \dalg{} scores (\%) over ten runs. The change in
overall accuracy ($\Delta$ Acc.) is relative to calibration with
all positions, in percentage points before rounding. The last
two columns compare accuracy on the same subset of test questions
under the two calibration conditions.}
\label{tab:missing-labels}
\end{table*}

Table~\ref{tab:missing-labels} shows that overall accuracy can mask larger changes on questions whose correct position was absent from calibration. When D is omitted, small-pool accuracy falls by 0.51 points overall but by 1.95 points on questions with answer D, from 73.48\% to 71.53\%. In the large pool,
accuracy on the corresponding subset increases slightly for each omitted position. The aggregator shares its 19 weights across positions (Appendix~\ref{app:aggregation}), so it can score support for D even if D never occurs as a calibration target. These results concern option positions. The meaning of each option changes from question to question.

\subsection{Cross-Dataset Transfer}
\label{app:dataset-transfer}

We hold out each benchmark in turn and learn a new allocation
from the calibration questions of the other seven benchmarks.
We evaluate this allocation with plurality voting, a residual
aggregator trained on the seven source datasets, or an aggregator
refitted on labeled target questions. We call the transfer of
both the allocation and the source aggregator \emph{full transfer}.
For comparison, \emph{target calibration} learns both components
on the target dataset. We report results under the original stage
assignments and over ten random assignments.

\begin{table*}[!tp]
\centering
\small
\setlength{\tabcolsep}{2pt}
\renewcommand{\arraystretch}{1.06}
\begin{tabular*}{\textwidth}{@{\extracolsep{\fill}}lllcccc@{}}
\toprule
& & & \multicolumn{2}{c}{Original split}
& \multicolumn{2}{c}{Mean over ten runs} \\
\cmidrule(lr){4-5}\cmidrule(lr){6-7}
Allocation & Aggregator & Target labels & Small & Large & Small & Large \\
\midrule
Source & Plurality & No & 76.00 / 75.82 & 88.29 / 88.17 & 76.13 / 75.98 & 88.17 / 88.07 \\
Source & Target & Yes & 76.55 / 76.34 & 87.96 / 87.81 & 76.78 / 76.61 & 88.27 / 88.15 \\
Source & Source & No & 75.91 / 75.75 & 88.31 / 88.16 & 75.72 / 75.56 & 88.29 / 88.16 \\
Target & Target & Yes & 78.26 / 78.07 & 88.32 / 88.19 & 77.95 / 77.76 & 88.66 / 88.56 \\
\midrule
\multicolumn{3}{l}{Full transfer minus target calibration (points)}
& -- & -- & $-2.23$ / $-2.20$ & $-0.37$ / $-0.39$ \\
\bottomrule
\end{tabular*}
\caption{Accuracy / macro-F1 (\%) averaged equally over the eight
held-out benchmarks. Source and Target identify the data used to
fit each component. Plurality requires no fitting. The third
column indicates whether fitting uses labeled target questions.
Differences use unrounded scores.}
\label{tab:dataset-transfer}
\end{table*}

Table~\ref{tab:dataset-transfer} shows that full transfer lowers
mean accuracy relative to target calibration by 2.23 points in
the small pool and 0.37 in the large pool across ten runs.
Holding the transferred allocation fixed, refitting the aggregator
on the target raises small-pool accuracy from 75.72\% to 76.78\%
and changes large-pool accuracy from 88.29\% to 88.27\%.
Without target labels, Uniform with plurality voting provides a
simple reference (Table~\ref{tab:allocation-aggregation}). At
76.52\% and 87.79\%, it scores 0.80 points above full transfer
in the small pool and 0.50 points below it in the large pool.

\begin{table*}[!tp]
\centering
\small
\setlength{\tabcolsep}{3pt}
\renewcommand{\arraystretch}{1.05}
\begin{tabular*}{\textwidth}{@{\extracolsep{\fill}}lrrrrrr@{}}
\toprule
& \multicolumn{3}{c}{Small-model pool}
& \multicolumn{3}{c}{Large-model pool} \\
\cmidrule(lr){2-4}\cmidrule(lr){5-7}
Held-out dataset & Target & Transfer & $\Delta$
& Target & Transfer & $\Delta$ \\
\midrule
ARC-Easy & 95.92 & 95.96 & $+0.04$ & 98.79 & 98.86 & $+0.07$ \\
ARC-Challenge & 89.68 & 88.66 & $-1.02$ & 96.04 & 96.29 & $+0.25$ \\
OpenBookQA & 87.60 & 85.80 & $-1.80$ & 96.28 & 96.36 & $+0.08$ \\
RACE & 80.90 & 80.15 & $-0.74$ & 90.98 & 90.77 & $-0.22$ \\
LogiQA & 53.03 & 46.81 & $-6.22$ & 70.81 & 68.99 & $-1.83$ \\
AQuA-RAT & 80.55 & 79.45 & $-1.10$ & 89.25 & 89.53 & $+0.28$ \\
MedQA-USMLE & 61.62 & 56.41 & $-5.21$ & 81.58 & 80.94 & $-0.64$ \\
MMLU & 74.31 & 72.56 & $-1.75$ & 85.56 & 84.60 & $-0.96$ \\
\midrule
Mean & 77.95 & 75.72 & $-2.23$ & 88.66 & 88.29 & $-0.37$ \\
\bottomrule
\end{tabular*}
\caption{Mean accuracy (\%) over ten runs for each held-out dataset. Target uses target calibration. Transfer learns both components from the other seven datasets. Each $\Delta$ is Transfer minus Target in percentage points before rounding.}
\label{tab:transfer-by-dataset}
\end{table*}

Table~\ref{tab:transfer-by-dataset} shows that the effect of transfer varies across benchmarks. The largest small-pool drops occur on LogiQA (6.22 points) and MedQA-USMLE (5.21 points). In the large pool, full transfer matches target calibration to within 0.30 points on five benchmarks, but accuracy still falls
by 1.83 points on LogiQA. 

\section{Related Work}

\subsection{Repeated Sampling and Budget Allocation}

Self-consistency and Agent Forest aggregate repeated LLM samples by voting \citep{wang2022self,li2024more}. Adaptive-Consistency uses answer agreement to stop sampling \citep{aggarwal2023adaptive}, while ReASC also considers response confidence \citep{kim2026reliability}. Blend-ASC distributes a sampling budget
across questions \citep{feng2026optimal}. BEST-Route jointly selects a model and its sample count \citep{ding2025best}, so all samples for a query come from one model. ModelSwitch splits the budget equally across models and allows early stopping based on agreement \citep{chen2026modelswitch}. This initial split ignores differences in how much new information each model provides. SPLIT jointly
allocates compute to sampling and verification \citep{iyengar2026split}. It ranks allocations by the probability that a verifier selects a correct answer, so the preferred allocation can change with the verifier.

\subsection{Multi-LLM Aggregation and Routing}

LLM-Blender and URG combine response ranking with generation \citep{jiang2023llm,lv2024urg}, while Mixture-of-Agents lets successive layers of models refine earlier responses \citep{wang2025mixture}. Other aggregation rules account for model accuracy and correlations among answers \citep{ai2026beyond}.
A model may deserve substantial weight in a vote even when another sample from it would add little information. Routing methods use cascades \citep{chen2024frugalgpt,chang2026cascadedebate}, reward signals \citep{lu2024routing}, or cost and latency constraints \citep{zhao2025skyllm} to decide which models to query. Selecting two models, for example, leaves open whether to split four calls evenly or assign three calls to one model and one to the other.

\subsection{Budgeted Ensemble Selection and Guarantees}

ThriftLLM provides an instance-dependent approximation guarantee for cost-constrained model selection \citep{huang2025thriftllm}, while RACER controls the risk of misrouting a query to a set of models \citep{hao2026racer}. Neither guarantee quantifies the information gained from repeated calls to a selected model. \citet{turkmen2026don} use mutual information to select LLMs with correlated errors. Each model enters the subset at most once, excluding repeated sampling from the comparison. Beyond LLMs, \citet{krauseandreas2008near} use submodularity to analyze sensor placement. For modality selection, \citet{cheng2022greedy} derive a greedy guarantee that accounts for dependence among modalities given the label. Their analysis leaves open whether greedy selection with exact gains can spend the entire budget on one model and miss nearly all the information that other models provide jointly.

\end{document}